%% file: main.tex
\documentclass[10pt,twocolumn,letterpaper]{article}

\usepackage[pagenumbers]{cvpr} 

\usepackage{graphicx}
\usepackage{booktabs}
\usepackage{xcolor}
\usepackage{mathtools}
\usepackage{amssymb}
\definecolor{gaincolor}{HTML}{FF00FF}
\newcommand{\up}[1]{\textsuperscript{\textcolor{gaincolor}{+#1}}}
\newcommand{\down}[1]{\textsuperscript{\textcolor{gray}{$-$#1}}}

\definecolor{cvprblue}{rgb}{0.21,0.49,0.74}
\usepackage[pagebackref,breaklinks,colorlinks,allcolors=cvprblue]{hyperref}

\def\confName{CVPR}
\def\confYear{2027}

\title{ActionCap: Robot Action Logs as Free Supervision for Motion Captioning}

\author{
Ruozhen He\textsuperscript{1},
Qihua Dong\textsuperscript{2},
Nisarg A. Shah\textsuperscript{3},
Vicente Ordonez\textsuperscript{1} \\
\textsuperscript{1}Rice University \quad
\textsuperscript{2}Northeastern University \quad
\textsuperscript{3}Johns Hopkins University \\
\texttt{\{catherine.he,vicenteor\}@rice.edu} \\
\texttt{dong.qih@northeastern.edu} \quad
\texttt{nshah82@jhu.edu}
}

\begin{document}
\maketitle
\input{sec/0_abstract}    
\input{sec/1_intro}
\input{sec/2_related}
\input{sec/3_method}
\input{sec/4_exp_setup}

\input{sec/5_exp}
\input{sec/6_conclusions}

{
    \small
    \bibliographystyle{ieeenat_fullname}
    \bibliography{main}
}

\input{sec/X_suppl}

\end{document}

%% file: sec/0_abstract.tex
\begin{abstract}

We propose ActionCap, a framework for motion captioning that leverages action logs from teleoperated robot video as free supervision. 
Unlike generic video captioners, a motion captioner is able to generate detailed descriptions about how objects are being manipulated and moved. 
A captioner trained with ActionCap can describe 
how far a robot arm gripper travels, in which direction, and when the gripper has closed. These generated descriptions could help automatically scale up annotations for robot manipulation video. 
From the logs of $74{,}591$ episodes from the DROID dataset, we automatically extract $536{,}030$ atomic motion facts, such as the distance and direction of each reach, and render them as dense captions and as multiple-choice question-answer pairs for training a vision-and-language model. 
We also propose ActionCap-Bench, an evaluation benchmark with an in-domain 
teleoperated split and an out-of-domain UMI split of demonstrations recorded with a hand-held gripper. Our benchmark performs automated evaluation by comparing a generated caption against action logs.
ActionCap improves motion captioning scores by an average of 17.9\% across four base models on the held-out teleoperated split. The gains also transfer to other domains, with an average of 10.0\% on UMI demonstrations and 9.6\% on the external RoboFine-Bench, showing that motion descriptions generalize beyond the training setup.
\end{abstract}

%% file: sec/1_intro.tex
\section{Introduction}
\label{sec:intro}

Models that act in the physical world can learn motion from video paired with motion-centric text~\citep{belkhale2024rt, du2023learning, ye2025latent}. A model that manipulates objects needs to know that a robot arm travels downward and then closes its fingers, not merely that a kitchen counter is in view. However, generic datasets with video-text pairs available at scale are mostly scene-centric~\citep{chen2024panda, chen2024sharegpt4video}. They name objects, places and events, while saying very little about precisely how things move.

\begin{figure*}[t]
\centering
\includegraphics[width=0.8\linewidth]{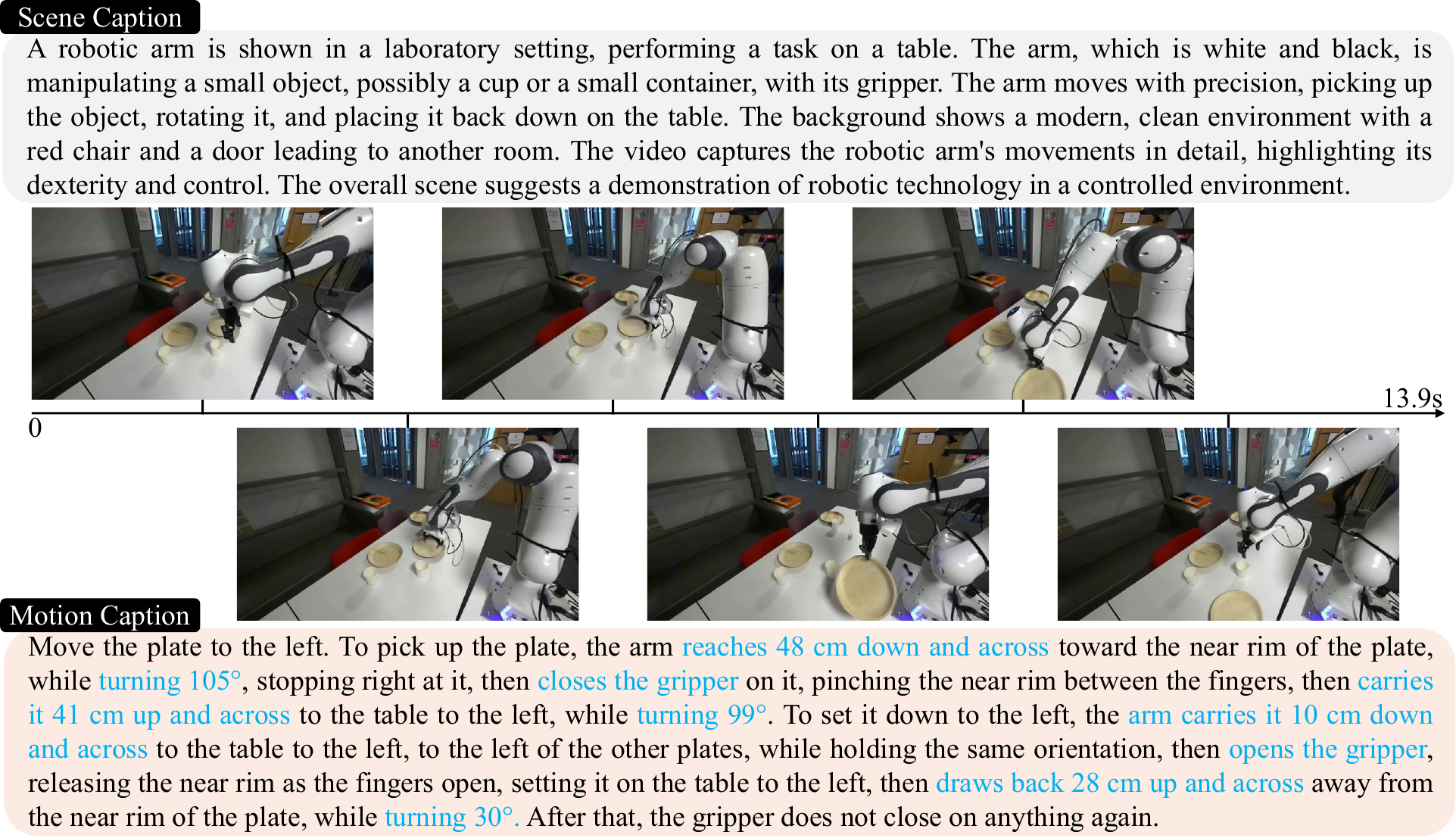}
\caption{Scene captioning and motion captioning have different focuses. The upper caption is from an off-the-shelf Qwen3-VL-4B. It describes the scene while lacking the precise details a motion captioner produces.}
\vspace{-0.15in}
\label{fig:teaser}
\end{figure*}

One way to get captions at scale is to generate them with a video captioner. 
Most captioners learn from descriptions of general video~\citep{zhang2024llava, wang2024tarsier}, and benchmarks of fine-grained motion show that video-and-language models often fail to describe how things move~\citep{hong2025motionbench, tu2026favor}.
Asked to describe a robot placing a plate, they write about the scene and stay vague about the motion. Figure~\ref{fig:teaser} shows such a scene caption and a motion caption for the same clip. The other option is human annotation, which is costly and imprecise.
A precise motion caption should state how far the gripper travels and in which direction, how much it rotates, and when and where it closes. These quantities are hard to judge by watching a video.

We observe that the supervision for motion captioning is already recorded on teleoperated robot datasets~\citep{khazatsky2024droid, walke2023bridgedata}. 
They record each task as an episode, logging the end-effector pose and the gripper state at every video frame. These logs are precise by construction, since the robot measures them itself rather than an annotator judging them from the video. Yet they are rarely used as language supervision. Datasets provide action logs for policy learning and pair each episode with only a one-line task instruction~\citep{o2024open}.
Logged data is also limited in scale, since every episode needs a robot or a dedicated device and an operator. In contrast, general manipulation videos that can potentially teach models are available at scale, from human demonstrations to web footage and rollouts of deployed policies, but they have no action logs.

We propose ActionCap, a framework that turns action logs into training data for motion captioning of robot manipulation video. 
ActionCap first splits each episode into segments at the moments the gripper closes or opens and where a robot arm pauses. For each segment, it reads from the log how far the gripper moves, in which direction and how much it turns. We call each such measured segment a motion fact, and write it as a sentence from a fixed template, for example ``reaches most of the arm's reach down and across toward the plate''. 
The log cannot tell which object is grasped or how the fingers hold it, so a multimodal LLM annotator~\citep{qwen3.8flashnext, gemini_38_flash} labels these from the video, and the sentences and labels are joined into one dense caption per episode. Each motion fact also yields multiple-choice questions, such as how far the gripper travels during a reach, whose correct answer is read from the log. From $74{,}591$ DROID episodes, this gives $536{,}030$ motion facts over all episodes, without human annotation. We fine-tune VLMs on these captions and questions with video as the only input, so the trained captioner can describe motion in videos that do not have a log.

Action logs of episodes held out from training also serve as the measurement for evaluation. We build ActionCap-Bench with two splits. The in-domain teleoperated split uses $1{,}000$ DROID episodes held out from training. The out-of-domain Universal Manipulation Interface (UMI) split uses $1{,}000$ episodes of FastUMI~\citep{zhaxizhuoma2025fastumi}, in which people perform tasks with a hand-held gripper whose position is tracked, so the video shows human demonstrations with action logs. Following prior work~\citep{liu2026motionatlas, hu2026finevla}, we evaluate captions through question answering. An external judge model reads only the generated caption and then answers multiple-choice questions. To evaluate the video understanding ability of captioners, we ask the VLMs directly about the video with the same questions to measure video question answering. We also evaluate on RoboFine-Bench~\citep{hu2026finevla}, an external benchmark of fine-grained manipulation across ten robot datasets.

Our contributions are summarized as follows.
\begin{itemize}
\item We propose ActionCap, which teaches VLMs to caption motion using dense captions and log-verified question-answer pairs derived from robot action logs.
\item  We build ActionCap-Bench, a benchmark with a teleoperated split and a UMI split whose questions are answered from action logs. A caption is evaluated by how many of these questions a judge model answers correctly from the caption alone.
\item Trained on a single teleoperated domain, ActionCap improves motion captioning in-domain, on the out-of-domain UMI split, and on unseen robots in RoboFine-Bench. More notably, it matches or even exceeds all four base models on video question answering.
\end{itemize}

%% file: sec/2_related.tex
\section{Related Work}
\label{sec:related_motion}

\paragraph{Video captioning.}
Video-and-language models (VLMs) pair strong visual encoders with large language models to describe video~\citep{cheng2024videollama, zhang2024llava, wang2024internvideo2, bai2025qwen3, zhu2025internvl3}, and dense captioners add temporal localization~\citep{yang2023vid2seq}. Captions distilled from strong models now train both video understanding and generation~\citep{chen2024sharegpt4video, chen2024panda, wang2024tarsier, liu2024sora}. Benchmarks of fine-grained motion show that these models still miss how things move~\citep{hong2025motionbench, tu2026favor}, and \citet{liu2026motionatlas} train a region-level motion captioner on human-annotated web video. Sensor- and retrieval-augmented methods enrich egocentric captions~\citep{nakamura2021sensor, xu2024retrieval}, but need the sensors or a retrieval corpus at inference. We instead take motion supervision from robot action logs and train a captioner that needs only video.

\vspace{-0.1in}
\paragraph{Robot manipulation datasets.}
Some robot datasets record video together with the robot state and actions. DROID~\citep{khazatsky2024droid} collects 76K teleoperated trajectories in diverse scenes, and Open X-Embodiment~\citep{o2024open} unifies data from 22 embodiments, including RT-1~\citep{brohan2022rt}, BC-Z~\citep{jang2022bc} and BridgeData~V2~\citep{walke2023bridgedata}. RH20T~\citep{fang2024rh20t}, RoboMIND~\citep{wu2024robomind} and AgiBot~World~\citep{bu2025agibot} extend the range of tasks and embodiments. Universal Manipulation Interface (UMI)~\citep{chi2024universal} and FastUMI~\citep{zhaxizhuoma2025fastumi} record human demonstrations with a hand-held gripper in a robot-compatible action format. These datasets usually pair each episode with a short task instruction, which is far coarser than the motion in their logs.

\vspace{-0.1in}
\paragraph{Language annotation for embodied data.}
Beyond the instructions collected with the data~\citep{khazatsky2024droid, o2024open}, prior work relabels robot episodes with VLMs to augment instructions for policy learning~\citep{xiao2022robotic, blank2024scaling}, or recaptions them in more detail, as part of a larger VLA~\citep{fang2026molmoact2} or as a dataset with human review~\citep{wang2026qwen}. RT-H~\citep{belkhale2024rt} and embodied chain-of-thought reasoning~\citep{zawalski2024robotic} derive short language motions such as ``move the arm forward'' from proprioception, as intermediate steps for a policy. \citet{suzuki2026proprioception} feed proprioception into a VLM prompt and improve caption directionality on two simulated tasks. Robo2VLM~\citep{chen2025robo2vlm} derives visual questions from end-effector pose and gripper aperture to benchmark and fine-tune VLMs. ActionCap turns the action logs into dense captions as well as log-verified questions, and trains a captioner that needs no proprioception at inference. This relates to world models that use language as control-state supervision~\citep{team2606kairos, xiang2025pan}. ActionCap-Bench complements benchmarks of manipulation understanding~\citep{hu2026finevla, xia2026roboprocessbench, sermanet2023robovqa, zhao2025manipbench} by keying most of its answers to the robot's own logs.

\begin{figure*}[t]
\centering
\includegraphics[width=0.9\textwidth]{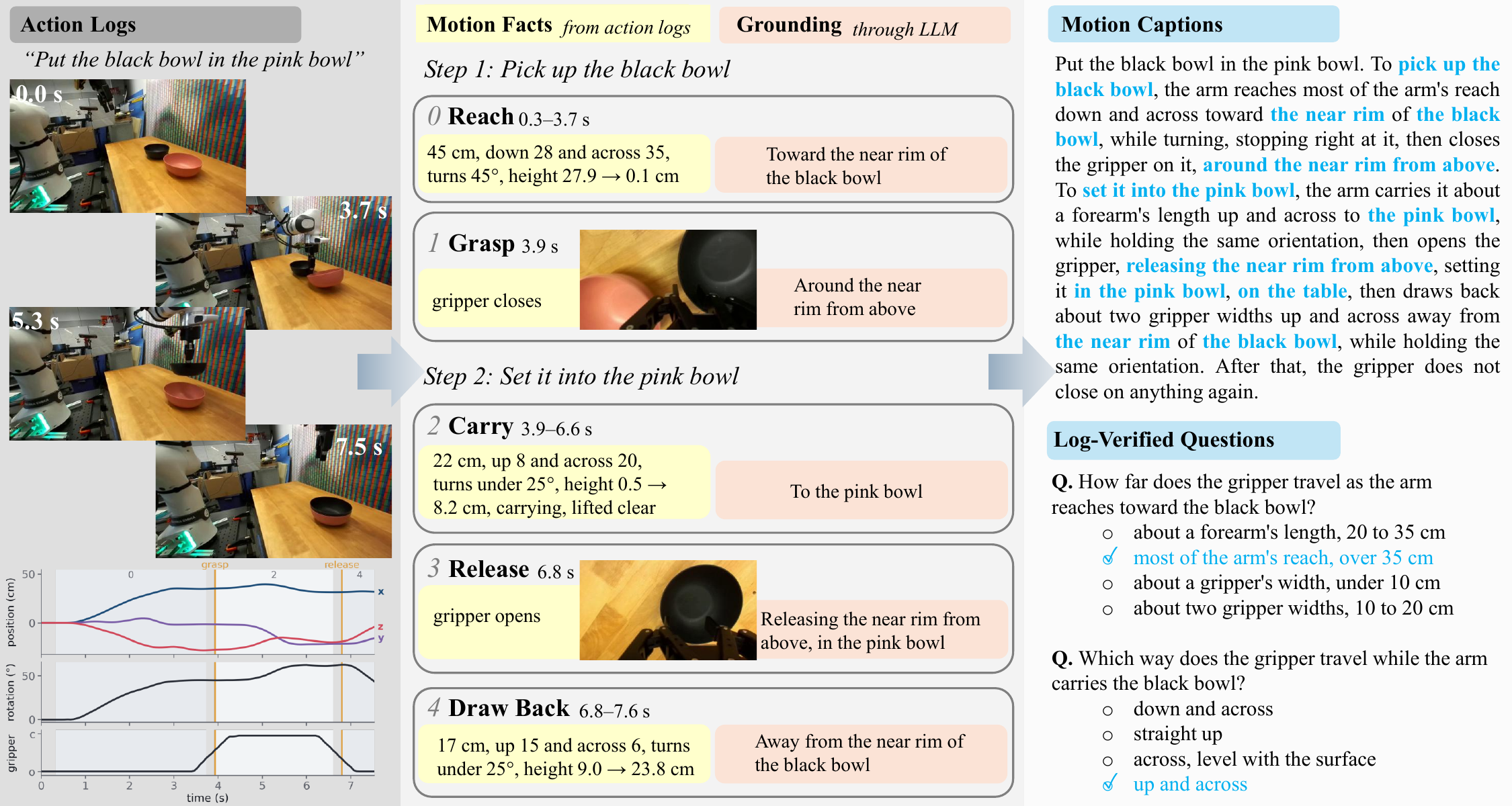}
\caption{Overview of the ActionCap pipeline. The action log records the gripper's position, rotation and opening at every frame. Then we convert the action log into motion facts, each with the distance, rise, rotation and height measured from the log. An LLM annotator then labels each fact with the object and part it acts on. Finally, we compose the caption from the facts and the labels. Words in blue come from the annotator, and every magnitude and direction comes from the log. The same facts give multiple-choice questions whose answers are read from the log. ActionCap uses both captions and log-verified questions as supervision. }
\vspace{-0.15in}
\label{fig:pipeline}
\end{figure*}

%% file: sec/3_method.tex
\section{Method}
\label{sec:method}

To teach models to caption motions, ActionCap turns robot action logs into supervision for a captioner that sees only video (Figure~\ref{fig:pipeline}). Each teleoperated episode $i$ comes with a task instruction $u_i$, a video $V_i = (v_1, \dots, v_T)$ and an action log that records, at every frame $t$, the end-effector position $\mathbf{p}_t \in \mathbb{R}^3$ with height $z_t$, its orientation $\mathbf{R}_t$ and the gripper closure $g_t \in [0, 1]$. We convert the log into motion facts $F_i = (f_1, \dots, f_K)$, where fact $f_k$ covers frames $s_k$ to $e_k$ and records what the gripper did over them. An LLM annotator labels each fact with grounded labels the log cannot see, giving $L_i = (\ell_1, \dots, \ell_K)$, and a fixed composer writes the motion caption $c_i = \mathrm{compose}(F_i, L_i)$. 
The composer is a fixed set of sentence templates, which fills one template per fact with its measured quantities and labels. From the same facts, we generate multiple-choice questions. Each question $q$ asks about one quantity of one fact, such as how far the gripper travels during a reach, and its answer $a$ comes from $F_i$. We then fine-tune a VLM to generate motion caption $c_i$ and the answers $a$ from the video $V_i$ alone, so that it can work on manipulation videos without action logs.

\subsection{Motion Facts from Action Logs}
Teleoperated robot datasets record an action log alongside every video. The robot writes it at every frame in metric units, so it states how far the gripper moves, which way, how much it turns and when it grasps. That is exactly what a detailed motion caption should say, and it comes free with every episode. The log still cannot teach a captioner directly. It is a stream of numbers recorded per frame rather than language, while a caption describes a handful of actions. For example, a move along $+y$ is leftward in one camera and toward the viewer in another. It also says nothing about what the gripper acts on. We therefore convert the log into motion facts, short spans of motion described by quantities a viewer can check from any camera angle, and leave what the log cannot see to the annotator.

At every frame $t$, the action log provides end-effector position $\mathbf{p}_t \in \mathbb{R}^3$ in the robot base frame, as well as its orientation as a rotation matrix $\mathbf{R}_t \in SO(3)$, which is converted from the logged roll, pitch, and yaw angles.
A grasp or a release is a crossing of the threshold
\begin{equation}
\scalebox{0.85}{$\tau_i = \min_t g_t + \lambda \bigl(\max_t g_t - \min_t g_t\bigr),$}
\end{equation}
where $\lambda \in (0,1)$ is a fixed fraction of the closure range of an episode.
We also split the motion where the arm slows to a near stop between reaches. These are local minima of the speed $\lVert \dot{\mathbf{p}}_t \rVert$ that are below its $\kappa$-quantile over the episode, where $\kappa \in (0,1)$ is fixed, so only the slowest moments of an episode can become a cut.
Consecutive moves in the same direction are merged.

Each segment becomes a motion fact $f_k$ with a type, a move, a grasp or a release, and its span $[s_k, e_k]$. For a move we record the distance $d_k = \lVert \mathbf{p}_{e_k} - \mathbf{p}_{s_k} \rVert$, split into its rise $\Delta z_k = z_{e_k} - z_{s_k}$ and its horizontal travel $h_k$, the rotation $\omega_k$ between $\mathbf{R}_{s_k}$ and $\mathbf{R}_{e_k}$, the height $z_t - \min_{t'} z_{t'}$ above the working surface at each end, and whether the gripper holds an object. 
A carry is a drag if its height above the surface stays below a fixed threshold $\delta$.
We describe a move by its rise and horizontal travel rather than by left or right, because left and right are relative.

\subsection{Grounded Motion Captions}
Motion facts say how the gripper moves but not what it interacts with. ``Moves about a forearm's length up and across'' does not tell a viewer which object is carried or where it goes. A multimodal LLM can see the objects from the frames. However, when asked to write the caption it also restates the motion, and its estimates of distance and rotation are exactly what is challenging for generic captioners. We therefore divide the work. An LLM annotator labels only what the log cannot see, and a deterministic composer writes the caption from the facts and the labels together.

For each fact $f_k$, the annotator sees the first frame of the fact $v_{s_k}$.
For a grasp or a release, this frame is taken from the camera mounted on the wrist of the robot, which shows the fingers and the object up close. Elsewhere it is taken from a camera beside the robot.
It also sees the instruction $u_i$ and the facts $F_i$ with their base-frame directions removed. The annotator returns the steps $(u_i^1, \dots, u_i^M)$ of the instruction and one label $\ell_k$ per fact,
\begin{equation}
\ell_k = (o_k, \pi_k, \gamma_k, \beta_k, m_k).
\end{equation}
The object $o_k$ is what the fact acts on, such as the plate. The part $\pi_k$ is where the fingers touch it, such as the near rim.
The grip $\gamma_k$ describes how the fingers hold it, such as pinching the near rim between the fingers. The destination $\beta_k$ is where a carry ends, such as the table to the left. The last entry, $m_k \in \{1, \dots, M\}$, is the index of the instruction step that the fact belongs to.
The annotator is never asked for a distance, an angle or a time, and any label field that states one is discarded.

The composer turns the facts $F_i$ and the labels $L_i$ into a caption. It is a deterministic composition with one sentence template per fact type, so every magnitude in a caption comes from the action log. For instance, a move is written with its direction, distance and target, as in ``reaches about two gripper widths horizontally toward the top of the blue ring, while holding the same orientation''. 
Facts with the same step $m_k$ share a sentence, so a pick-and-place reads as picking the object up and then setting it down. Every caption is written in two versions. The metric caption $c_i^{\mathrm{m}}$ states $d_k$ in centimetres and $\omega_k$ in degrees. 
The binned caption $c_i^{\mathrm{b}}$ names each distance by one of four sizes visible in every frame, from the width of the gripper to the full reach of the arm, with bin edges $b_1 < b_2 < b_3$. 
It calls a rotation turning above $\omega_{\min}$ and turning sharply above $\omega_{\mathrm{sharp}}$. A viewer cannot judge 22\,cm precisely from a video, but can tell the length of a forearm from the width of a gripper. The two versions differ only in how magnitudes are expressed. We train on the binned caption, $c_i = c_i^{\mathrm{b}}$.

\begin{table*}[t]
\centering
\small
\begin{minipage}[t]{0.48\textwidth}
\centering
\begin{tabular}{lcc}
\toprule
Model & Teleoperated (ID) & UMI (OOD) \\
\midrule
\textcolor{gray}{GPT-5.5} & \textcolor{gray}{42.7} & \textcolor{gray}{41.9} \\
\textcolor{gray}{GPT-5.4} & \textcolor{gray}{40.2} & \textcolor{gray}{38.6} \\
\textcolor{gray}{Claude Opus 5} & \textcolor{gray}{43.2} & \textcolor{gray}{45.3} \\
\textcolor{gray}{Claude Opus 4.8} & \textcolor{gray}{32.8} & \textcolor{gray}{32.1} \\
\textcolor{gray}{Claude Sonnet 5} & \textcolor{gray}{33.6} & \textcolor{gray}{36.4} \\
\textcolor{gray}{Claude Haiku 4.5} & \textcolor{gray}{33.1} & \textcolor{gray}{30.1} \\
\midrule
Qwen3-VL-4B & 32.5 & 26.3 \\
\quad \textbf{+ ActionCap} & \textbf{47.3}\up{14.8} & \textbf{33.1}\up{6.8} \\
\addlinespace
Qwen3.5-4B & 26.5 & 22.4 \\
\quad \textbf{+ ActionCap} & \textbf{47.8}\up{21.3} & \textbf{32.3}\up{9.9} \\
\addlinespace
Qwen3-VL-8B & 31.6 & 21.3 \\
\quad \textbf{+ ActionCap} & \textbf{48.2}\up{16.6} & \textbf{33.9}\up{12.6} \\
\addlinespace
Qwen3.5-9B & 29.8 & 23.1 \\
\quad \textbf{+ ActionCap} & \textbf{48.7}\up{18.9} & \textbf{33.6}\up{10.5} \\
\bottomrule
\end{tabular}
\caption{Motion captioning on ActionCap-Bench. A judge answers the benchmark's log-verified questions from the caption alone. 
}
\vspace{-0.15in}
\label{tab:main-caption}
\end{minipage}\hfill
\begin{minipage}[t]{0.48\textwidth}
\centering
\begin{tabular}{lcc}
\toprule
Model & Teleoperated (ID) & UMI (OOD) \\
\midrule
\textcolor{gray}{GPT-5.5} & \textcolor{gray}{67.3} & \textcolor{gray}{70.2} \\
\textcolor{gray}{GPT-5.4} & \textcolor{gray}{58.7} & \textcolor{gray}{60.9} \\
\textcolor{gray}{Claude Opus 5} & \textcolor{gray}{68.7} & \textcolor{gray}{72.6} \\
\textcolor{gray}{Claude Opus 4.8} & \textcolor{gray}{58.5} & \textcolor{gray}{58.8} \\
\textcolor{gray}{Claude Sonnet 5} & \textcolor{gray}{55.5} & \textcolor{gray}{57.8} \\
\textcolor{gray}{Claude Haiku 4.5} & \textcolor{gray}{54.9} & \textcolor{gray}{54.9} \\
\midrule
Qwen3-VL-4B & 46.7 & 49.0 \\
\quad \textbf{+ ActionCap} & \textbf{53.0}\up{6.3} & \textbf{51.0}\up{2.0} \\
\addlinespace
Qwen3.5-4B & 47.7 & 47.9 \\
\quad \textbf{+ ActionCap} & \textbf{56.1}\up{8.4} & \textbf{52.5}\up{4.6} \\
\addlinespace
Qwen3-VL-8B & 49.7 & 46.6 \\
\quad \textbf{+ ActionCap} & \textbf{57.3}\up{7.6} & \textbf{49.3}\up{2.7} \\
\addlinespace
Qwen3.5-9B & 51.0 & 46.7 \\
\quad \textbf{+ ActionCap} & \textbf{56.4}\up{5.4} & \textbf{52.4}\up{5.7} \\
\bottomrule
\end{tabular}
\caption{Video question answering on ActionCap-Bench. The model answers the log-verified questions from the video directly without writing a caption.}
\label{tab:main-vqa}
\vspace{-0.15in}
\end{minipage}
\end{table*}

\subsection{Log-Verified Questions}
Both captioning and video question answering require video understanding abilities and take videos as input and output captions or answers in natural language. A caption is supervised as a whole, so it can stay vague about the details we care about. Questions single out one detail at a time and ask the model to commit to an answer. We build questions from the same motion facts, so their answers are read from the log rather than from a model and add supervision without adding label noise.

There are six types, $\sigma$, of questions. Four ask about a move $f_k$, including its direction, extent, rotation, or end height. One asks which fact follows $f_k$, and one asks how many times the gripper grasps in an episode. Each type $\sigma$ has a fixed set of possible answers $\Omega_\sigma$ and an answer function $\phi_\sigma$ that computes the correct answer from the facts of the episode,
\vspace{-0.04in}
\begin{equation}
a = \phi_\sigma(F_i, k), \qquad a \in \Omega_\sigma .
\end{equation}
\vspace{-0.04in}
For the extent, $\Omega_\sigma$ is the four distance bins of the binned caption, and $\phi_\sigma$ returns the bin that contains $d_k$. For the direction, $\Omega_\sigma$ is straight up, straight down, horizontally, up and across, and down and across. For the rotation, $\Omega_\sigma$ is no rotation, a little and sharply. For the end height, $\Omega_\sigma$ is four bins of the height of the gripper above the surface at frame $e_k$. For the next fact, $\Omega_\sigma$ is the type, and for the grasp count it is the number of grasps.

Each question is written from a template for a type $\sigma$, and specifies the event and the object, as in ``How far does the gripper travel as the arm reaches toward the black bowl?''. The object comes from the annotator label, but the answer is computed only from the log. The wrong options are drawn from $\Omega_\sigma \setminus \{a\}$, so all options come from the same set and their wording does not reveal the answer. In some types, one answer covers most questions. We therefore subsample the questions of each type so that no single answer has a share above $\rho$.

\subsection{Objective}
In both captioning and question answering, the model receives a video $V$ and a text prompt $x$, and generates a text $y$.
For captioning $y = c_i$, and for question answering $x$ holds the questions with their options and $y$ their answers. Both are trained with a next-token loss over training examples in $\mathcal{D}$,
\begin{equation}
\scalebox{0.85}{$\mathcal{L}(\theta) = -\,\mathbb{E}_{(V, x, y) \sim \mathcal{D}} \sum_{j} \log p_\theta\bigl(y_j \mid V, x, y_{<j}\bigr).$}
\end{equation}

Fine-tuning on one domain can narrow what the model does well. Inspired by~\citet{wortsman2022robust}, we interpolate between the weights of a pretrained and a fine-tuned model. We update the base weights with a fraction $\alpha$ of the learned update,
\begin{equation}
\theta_\alpha = \theta_0 + \alpha\,\Delta\theta, \qquad \alpha \in [0, 1],
\end{equation}
where $\alpha$ is the interpolation weight, $\theta_0$ denotes the base weights and $\Delta\theta$ the update learned by fine-tuning.

%% file: sec/4_exp_setup.tex
\section{Experimental setup}
\label{sec:setup}

\begin{table*}[t]
\centering
\small
\begin{tabular}{lccccc}
\toprule
 & \multicolumn{4}{c}{Captioning (Hard Setting)} & VQA \\
\cmidrule(lr){2-5}\cmidrule(lr){6-6}
Model & Overall & Consistency & Coverage & Anti-halluc. & Accuracy \\
\midrule
Qwen3-VL-4B & 57.4 & 55.6 & 29.6 & 87.0 & 43.5 \\
\quad \textbf{+ ActionCap} & \textbf{66.8}\up{9.4} & \textbf{65.6}\up{10.0} & \textbf{42.3}\up{12.7} & \textbf{92.5}\up{5.5} & \textbf{45.6}\up{2.1} \\
\addlinespace
Qwen3.5-4B & 54.9 & 51.6 & 17.2 & 95.8 & 44.1 \\
\quad \textbf{+ ActionCap} & \textbf{67.6}\up{12.7} & \textbf{66.1}\up{14.5} & \textbf{43.5}\up{26.3} & \textbf{93.3}\down{2.5} & \textbf{45.8}\up{1.7} \\
\addlinespace
Qwen3-VL-8B & 58.6 & 56.3 & 32.8 & 86.6 & 44.4 \\
\quad \textbf{+ ActionCap} & \textbf{66.5}\up{7.9} & \textbf{65.0}\up{8.7} & \textbf{42.9}\up{10.1} & \textbf{91.6}\up{5.0} & \textbf{47.2}\up{2.8} \\
\addlinespace
Qwen3.5-9B & 59.0 & 56.2 & 27.2 & 93.6 & 43.0 \\
\quad \textbf{+ ActionCap} & \textbf{67.2}\up{8.2} & \textbf{65.8}\up{9.6} & \textbf{43.3}\up{16.1} & \textbf{92.4}\down{1.2} & \textbf{43.2}\up{0.2} \\
\bottomrule
\end{tabular}
\caption{RoboFine-Bench, 463 clips from ten robot datasets. Nine of them are unseen in training and one is DROID, separated in Table~\ref{tab:robofine-source}. Generated captions are judged by Gemini~3.8~Flash with the official prompt, parser, and scoring in hard setting. }
\vspace{-0.1in}
\label{tab:robofine}
\end{table*}

\paragraph{Data.}
Of the $74{,}591$ episodes in DROID, the last $1{,}000$ in dataset order form the test set with $7{,}375$ motion facts. The $72{,}348$ episodes before them that the annotator labeled successfully form the training set, containing $519{,}263$ facts. Qwen3.8-Flash-Next~\citep{qwen3.8flashnext} further labels the training facts with what the log cannot see, such as the object, the grip and the destination. Similarly, Gemini~3.8~Flash~\citep{gemini_38_flash} labels the test facts followed by filtering and human audit. The teleoperated split of ActionCap-Bench has $64{,}599$ questions over the $1{,}000$ test episodes, and the UMI split has $78{,}771$ questions over $1{,}000$ FastUMI episodes. Each split is divided about evenly between the caption track, where a judge~\cite{bai2025qwen3} answers from captions alone, and the video track, where the model answers from videos.

\vspace{-0.1in}
\paragraph{Implementation details.}
Our base VLMs are Qwen3-VL-4B-Instruct and Qwen3-VL-8B-Instruct~\citep{bai2025qwen3}, and Qwen3.5-4B and Qwen3.5-9B~\citep{qwen3.5}. We train LoRA adapters~\citep{hu2021lora} of rank 32, with scaling 64 and dropout 0.05, on every linear projection of the language model. For Qwen3-VL, they are the query, key, value, output and MLP projections, while the vision encoder and the merger are frozen. Frames are kept at the native resolution of DROID, $180\times320$. We train for two epochs with AdamW, a cosine schedule with $3\%$ warmup and an effective batch of 24 on 8 A100 GPUs. The 4B models use a learning rate of $10^{-4}$, and the 8B and 9B models $2\times10^{-4}$. We use the interpolation weight $\alpha = 0.75$ for every model. We set $\lambda = 0.45$, $\kappa = 0.25$ and $\delta = 4$\,cm. The adaptive threshold finds a grasp in $93.5\%$ of DROID episodes, against $81.0\%$ for a fixed threshold of 0.5. The distance bins have edges $b_1 = 10$, $b_2 = 20$ and $b_3 = 35$\,cm, and a rotation is mentioned from $\omega_{\min} = 25^\circ$ and called sharp from $\omega_{\mathrm{sharp}} = 60^\circ$. Each question has four options. We keep at most four questions per episode about moves and four about the order of events, and set $\rho = 0.40$, which leaves $222{,}734$ training questions over $72{,}017$ episodes.

%% file: sec/5_exp.tex
\section{Experiments}
\label{sec:experiments}

\begin{table}[t]
\centering
\small
\setlength{\tabcolsep}{5pt}
\begin{tabular}{lcc}
\toprule
Captioner & Teleop. & UMI \\
\midrule
Qwen3-VL-8B             & 31.6 & 21.3 \\
\quad + ActionCap & \textbf{48.2} & \textbf{33.9} \\
\midrule
\textit{Ground-Truth quality motion captions}  &  & \\
Rendered action logs & 42.6 & 34.8 \\
Training captions & \textbf{58.3} & --    \\
\bottomrule
\end{tabular}
\caption{Captioning on ActionCap-Bench when the judge reads text derived from the action logs instead of a caption from a model. The UMI split is used only for testing, so it has no training captions.}
\vspace{-0.1in}
\label{tab:log-ceiling}
\end{table}

\paragraph{Motion captioning.}
Table~\ref{tab:main-caption} shows that ActionCap improves every base model on both splits of ActionCap-Bench. On the teleoperated split, the gain is 14.8\% to 21.3\%. After training, the four models end within a 1.4\% difference, although their bases differ by 6.0\%. The training data, rather than the base model, sets the final level. The gains carry over to the out-of-domain UMI split, which is recorded with a hand-held gripper rather than a teleoperated robot. Regardless of differences in robot types and environments, every model transfers the improvement by 6.8\% to 12.6\%. 

RoboFine-Bench in Table~\ref{tab:robofine} further tests transfer, with 463 clips from 10 robot datasets, nine of which none of our models were trained on, and is evaluated under its own protocol. ActionCap increases the overall caption score by 7.9\% to 12.7\%, and again the fine-tuned models end close together within 1.1\%. Most of the gain comes from better coverage (10.1\% to 26.3\%) and consistency (8.7\% to 14.5\%), so the captions convey more of the motion and more accurately. Anti-hallucination improves for both Qwen3-VL models and falls slightly for both Qwen3.5 models, whose base models already achieve high scores. 

\begin{table}[t]
\centering
\small
\setlength{\tabcolsep}{2.5pt}
\begin{tabular}{lcccc}
\toprule
 & & \multicolumn{2}{c}{Qwen3-VL-8B} & Training \\
\cmidrule(lr){3-4}
Question type & Share & Base & +ActionCap & captions \\
\midrule
\multicolumn{5}{l}{\textit{Given coarsely or left out}} \\
\quad Timing of gripper events & 14.4 & 19.8 & 24.6 & 25.8 \\
\quad Timing of moves          & 14.4 & 28.2 & 41.7 & 43.6 \\
\quad Height at an event       & 9.6  & 18.5 & 24.2 & 26.1 \\
\quad Comparing two moves      & 3.0  & 17.1 & 27.2 & 31.5 \\
\quad All four                 & 41.4 & 22.2 & 30.7 & 32.5 \\
\midrule
\multicolumn{5}{l}{\textit{Stated in the caption}} \\
\quad Direction, distance, turn & 33.1 & 31.0 & 55.1 & 71.0 \\
\quad Object, grip, destination     & 16.0 & 42.6 & 65.5 & 86.4 \\
\quad Grasp count, event order      & 9.5  & 55.8 & 71.4 & 79.1 \\
\quad All stated                    & 58.6 & 38.2 & 60.6 & 76.5 \\
\bottomrule
\end{tabular}
\caption{Caption track accuracy by question type on the teleoperated split. Direction also covers lift or drag, and object the grasped part and the endpoint.}
\vspace{-0.15in}
\label{tab:qtypes}
\end{table}

\vspace{-0.15in}
\paragraph{Video question answering.}
Motion captioning is our main goal, but a fine-tuned captioner should not lose its original ability to understand videos and answer questions. Table~\ref{tab:main-vqa} shows that ActionCap also enhances the ability to understand videos. When answering questions from watching a video, every model improves on the teleoperated split by 5.4\% to 8.4\% and on the UMI split by 2.0\% to 5.7\%. On RoboFine-Bench's own questions, the last column of Table~\ref{tab:robofine} shows that the fine-tuned models match or slightly exceed their base models by 0.2\% to 2.8\%. Training on captions and questions from action logs, therefore, preserves video understanding on unseen robots.

\begin{table}[t]
\centering
\small
\setlength{\tabcolsep}{6pt}
\begin{tabular}{lcccc}
\toprule
 & \multicolumn{2}{c}{Qwen3-VL} & \multicolumn{2}{c}{Qwen3.5} \\
\cmidrule(lr){2-3}\cmidrule(lr){4-5}
Source & 4B & 8B & 4B & 9B \\
\midrule
DROID-RoboInter & +13.9 & +14.3 & +21.5 & +16.4 \\
\midrule
BC-Z & +10.1 & +8.0 & +9.2 & +10.8 \\
BridgeDataV2 & +13.1 & +11.2 & +23.8 & +15.6 \\
Galaxea & +3.8 & +2.8 & $-$1.6 & +1.2 \\
RDT & +12.0 & +11.3 & +10.9 & +9.2 \\
RH20T-RoboInter & +9.4 & +8.2 & +9.8 & +7.2 \\
RoboCoin & +4.6 & +2.0 & +11.2 & +7.5 \\
RoboMIND V1 & +7.6 & +9.1 & +14.0 & +6.5 \\
RoboMIND V2 & +11.2 & +7.0 & +10.4 & +8.6 \\
RT-1 & +7.1 & +4.7 & +16.9 & +1.7 \\
\midrule
Nine unseen & +8.8 & +7.1 & +11.7 & +7.1 \\
\bottomrule
\end{tabular}
\caption{Caption score gain of ActionCap on each source dataset of RoboFine-Bench. Full scores per source are in the supplementary materials.}
\vspace{-0.15in}
\label{tab:robofine-source}
\end{table}

\paragraph{RoboFine-Bench by source.}
Table~\ref{tab:robofine-source} gives the caption gain on each of the ten source datasets. DROID-RoboInter comes from our training dataset, and the other nine are new to our models. ActionCap improves 39 of the 40 pairs of source and model. The gain is largest on DROID and BridgeDataV2, and smallest on Galaxea, whose clips are the longest at a median of 84 seconds. On the nine unseen datasets it gains 7.1\% to 11.7\%, and on questions it stays within 2\% of the base models.

\vspace{-0.12in}
\paragraph{How many questions a motion caption can answer.}
The benchmark uses the same questions for the caption and video tracks, so some ask for more detail than a motion caption is meant to carry. About 41\% ask when an event happens, how high the gripper is at an event, or which of two moves is longer. Their answers are in the action log, and could be added to the training captions, but timestamps and exact heights depend on the speed and size of each robot and are not needed to describe how a manipulation is done in general. Our motion captions give them only coarsely or leave them out, so that they suit different robots.
As a reference, Table~\ref{tab:log-ceiling} gives the judge text derived from the action logs instead of a caption from a model. 
The training captions, which combine the log with the object labels of the annotator, score 58.3\% on the teleoperated split. We treat this as a high-quality reference for motion captioning in this evaluation. Table~\ref{tab:qtypes} shows why it is not higher. On the four question types above, the training captions reach only 32.5\%. The captions give no timestamps, and two moves in the same distance bin cannot be ordered. On the other 59\%, which ask what a caption does state, they reach 76.5\%. ActionCap helps Qwen3-VL-8B reach 48.2\%, 82.7\% of this standard. On the four coarse types it reaches 30.7\%, close to the training captions, so the remaining gap is in what a caption states, 60.6\% against 76.5\%, most of all the objects, grips and destinations. The action log written as text without object labels scores 42.6\%, below our motion captioner. It cannot say what is grasped or where it goes, and it states directions in the base frame of the robot. On the UMI split, which is not used in training, the captions of Qwen3-VL-8B + ActionCap reach 33.9\% against 34.8\% for the action logs of the same episodes written as text, 97.4\% of their score.

\begin{table}[t]
\centering
\small
\setlength{\tabcolsep}{5pt}
\begin{tabular}{lcccccc}
\toprule
 & \multicolumn{2}{c}{Teleop.} & \multicolumn{2}{c}{UMI} & \multicolumn{2}{c}{RoboFine} \\
\cmidrule(lr){2-3}\cmidrule(lr){4-5}\cmidrule(lr){6-7}
$\alpha$ & Cap. & VQA & Cap. & VQA & Cap.$^*$ & VQA \\
\midrule
0   & 31.6 & 49.7 & 21.3 & 46.6 & 54.5 & 44.4 \\
0.25      & 32.4 & 54.1 & 26.9 & 50.9 & 49.8 & 45.3 \\
0.5       & 45.8 & \textbf{57.3} & 33.5 & \textbf{51.7} & \textbf{64.9} & \textbf{47.9} \\
0.75      & 48.2 & \textbf{57.3} & \textbf{33.9} & 49.3 & 64.3 & 47.2 \\
1         & \textbf{48.8} & 55.0 & 33.2 & 45.7 & 62.8 & 43.7 \\
\bottomrule
\end{tabular}
\caption{The interpolation weight $\alpha$ on Qwen3-VL-8B. $\alpha=0$ is the base model and $\alpha=1$ the fully fine-tuned model. RoboFine Cap.$^*$ is evaluated with Qwen3-VL-8B as a local judge instead.}
\label{tab:alpha}
\end{table}

\begin{table}[t]
\centering
\small
\setlength{\tabcolsep}{3.5pt}
\begin{tabular}{lcccccc}
\toprule
 & \multicolumn{2}{c}{Teleop.} & \multicolumn{2}{c}{UMI} & \multicolumn{2}{c}{RoboFine} \\
\cmidrule(lr){2-3}\cmidrule(lr){4-5}\cmidrule(lr){6-7}
Training data & Cap. & VQA & Cap. & VQA & Cap.$^*$ & VQA \\
\midrule
Off-the-shelf        & 32.5 & 46.7 & 26.3 & 49.0 & 51.6 & 43.5 \\
\quad + captions     & 48.6 & 43.9 & 32.7 & 45.5 & 64.0 & 40.5 \\
\quad + questions       & 48.2 & 52.5 & 33.3 & 46.9 & 62.4 & 44.5 \\
\bottomrule
\end{tabular}
\caption{The effects of each type of data derived from action logs. We report the performance of fine-tuned Qwen3-VL-4B with different data.}
\vspace{-0.12in}
\label{tab:data}
\end{table}

\begin{figure*}[t]
\centering
\includegraphics[width=0.92\linewidth]{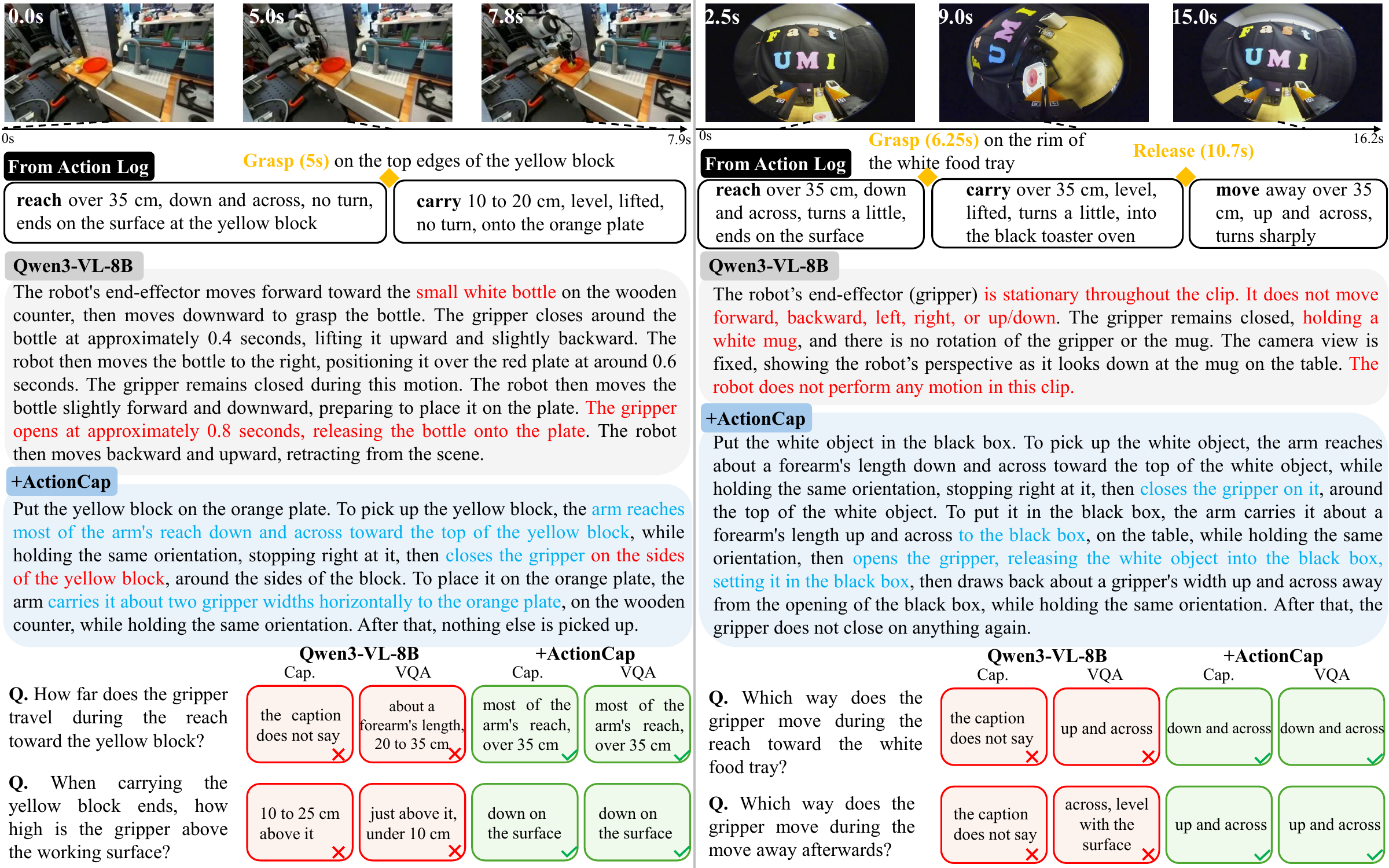}
\caption{Motion captions of Qwen3-VL-8B before and after training with ActionCap, on an in-domain teleoperated episode on the left and an out-of-domain UMI episode on the right. The boxes under the timeline give the motion recorded in the log. Red marks caption text that contradicts the log and blue marks text that matches it. }
\vspace{-0.15in}
\label{fig:qualitative}
\end{figure*}

\vspace{-0.12in}
\paragraph{Weight interpolation.}
We interpolate between the fine-tuned and the base weights with $\alpha$ to balance the motion captioning learned from action logs against the general video understanding of the base model. Table~\ref{tab:alpha} shows the effect of the interpolation weight $\alpha$ on Qwen3-VL-8B. Captioning on the in-domain teleoperated split increases with $\alpha$ and peaks at the fully fine-tuned model, $\alpha=1$. Every other track peaks at $\alpha=0.5$ or $0.75$ and falls at $\alpha=1$. The fully fine-tuned model even drops below the base model on out-of-domain question answering, by 0.9\% on the UMI split and 0.7\% on RoboFine-Bench. Fine-tuning on one robot domain trades general ability for in-domain fit, and interpolation recovers it without further training. At $\alpha=0.75$, the model reaches 48.2\% in domain, close to the 48.8\% at $\alpha=1$, and is ahead of its base model on all six tracks. The other three models peak at the same weights (supplementary materials), and we use $\alpha=0.75$ for all of them rather than tuning it per model. At $\alpha=0.25$, Qwen3-VL-8B describes each RoboFine-Bench clip with one sentence that restates the instruction, which puts that cell below the base model.

\vspace{-0.1in}
\paragraph{Action log derived text for training.}
Table~\ref{tab:data} separates the two kinds of log-derived data on Qwen3-VL-4B at $\alpha=1$. Captions alone improve captioning on the teleoperated split, but lower question answering on all three benchmarks. Adding the log-verified questions recovers most of it, by 8.6\%, 1.4\% and 4.0\%, while captioning stays within 1.6\%. The captions teach the model to describe motion, and the questions keep it able to understand video.

\vspace{-0.2in}
\paragraph{Qualitative examples.}
Figure~\ref{fig:qualitative} compares Qwen3-VL-8B before and after training with ActionCap on one episode from each split. On the teleoperated episode, the base model names the wrong object and says the gripper opens at 0.8 seconds, while the arm in fact holds the block until the end. The fine-tuned model describes the reach, the grasp and the short carry correctly, and its only error is the grip, which it places on the sides of the block rather than the top edges. On the UMI episode, the camera moves with the gripper, so the base model reports that the gripper does not move. After training, Qwen3-VL-8B describes the reach, the grasp, the carry, and the release correctly. On the four questions shown, the fine-tuned model is right both from its caption and from the video. The caption of the base model says nothing about three of them, and the base model answers all four incorrectly from the video. More are provided in the supplementary materials.

%% file: sec/6_conclusions.tex
\section{Conclusions}
This paper presents ActionCap, which turns the action logs recorded by teleoperated robot datasets into supervision for motion captioning. The logs become dense captions and log-verified questions, and a VLM trained on them learns to describe motion from video alone. We also build ActionCap-Bench, which evaluates captions and answers against action logs instead of human references. Trained on a single teleoperated domain, ActionCap improves motion captioning for four base models, in-domain, on the out-of-domain UMI split and on unseen robots in RoboFine-Bench, and maintains or even improves the video question answering performance.

\vspace{-0.15in}
\paragraph{Limitations and Future Work.}
Our captions give timing and heights only coarsely, so questions about when an event happens or how high the gripper is stay hard even for the training captions.  Object labels come from an LLM annotator, checked by a human audit on the test set, and captions are scored by a judge model with its own errors.
The conversion applies to any dataset that logs a gripper, so more robots and hand-held devices can be added. The trained captioner needs only video, so it can also label human demonstrations to supervise policy learning and video generation.

%% file: sec/X_suppl.tex
\clearpage
\setcounter{page}{1}

\appendix

This appendix provides details on data in Section~\ref{sec:appx-data}, additional implementation details in Section~\ref{sec:appx-impl}, prompts in Section~\ref{sec:appx-prompts}, the caption composer in Section~\ref{sec:appx-composer}, question details in Section~\ref{sec:appx-questions}, additional experimental results in Section~\ref{sec:appx-experiments}, and more qualitative examples in Section~\ref{sec:appx-qualitative}.

\section{Data Details}
\label{sec:appx-data}

\begin{figure*}[t]
\centering
\includegraphics[width=\textwidth]{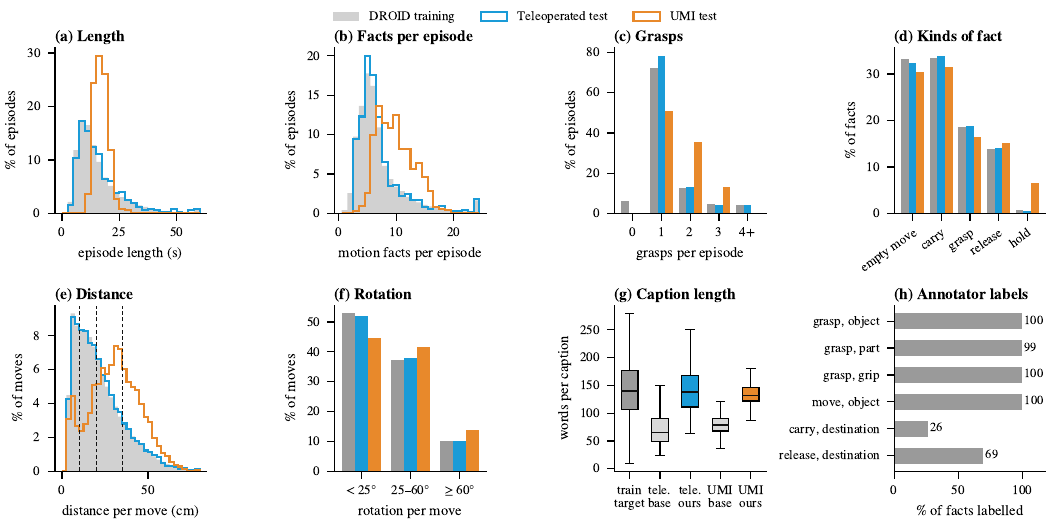}
\caption{Episodes and motion facts of the training set and the two ActionCap-Bench splits. (a) to (c) give the length, the number of facts and the number of grasps of each episode. (d) splits the facts by type, where an empty move is a reach or a move away and a carry is a move that holds an object. (e) shows the distance of each move, with the bin edges of the composer at 10, 20 and 35\,cm dashed, and (f) its rotation in the three rotation bins of the composer. (g) showcases the length of the training captions and of the captions of Qwen3-VL-8B before and after training. (h) provides the share of training facts for which the annotator fills each label entry.}
\label{fig:data-episodes}
\end{figure*}

\begin{figure*}[t]
\centering
\includegraphics[width=\textwidth]{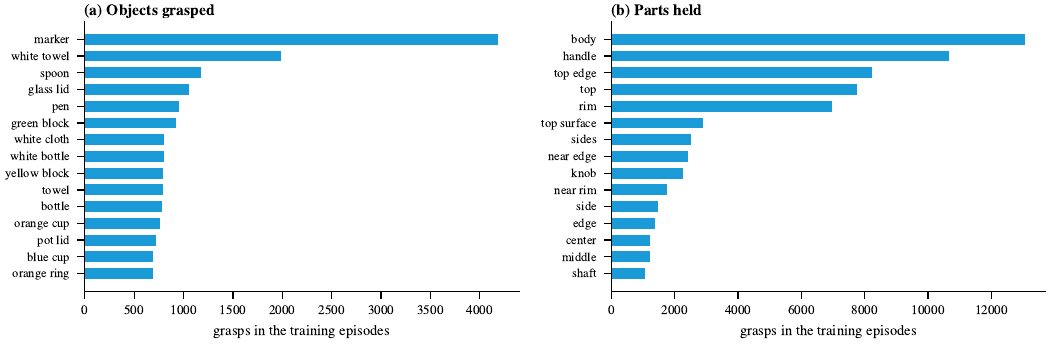}
\caption{The objects the gripper closes on and the parts it holds, as labeled by the annotator, over the grasps of the training episodes.}
\label{fig:data-labels}
\end{figure*}

\begin{figure*}[t]
\centering
\includegraphics[width=\textwidth]{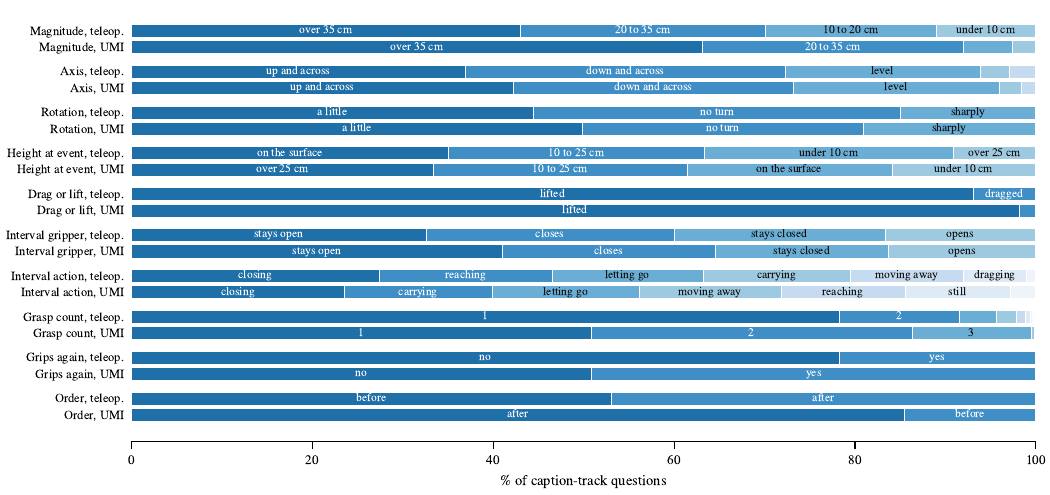}
\caption{Answers to the questions on the caption track of each split of ActionCap-Bench, most common first. Answers covering less than about 5\% of a type are not labeled. Compare questions are left out, since their options name the stretches of each clip.}
\label{fig:data-answers}
\end{figure*}

Action logs record the pose and opening of the gripper at every frame. ActionCap reads its motion facts from this log, so most of the statistics below describe what the robots measurably do rather than what our annotator sees. Table~\ref{tab:data-overview} summarizes the three sets we build from action logs. Figure~\ref{fig:data-episodes} compares their episodes and facts, Figure~\ref{fig:data-labels} shows what the annotator adds, and Figure~\ref{fig:data-answers} answers benchmark questions from action logs. Table~\ref{tab:data-sources} lists the tasks of the UMI split and the sources of RoboFine-Bench.

\begin{table*}[t]
\centering
\small
\setlength{\tabcolsep}{5pt}
\begin{tabular}{lccc}
\toprule
 & Training & Teleoperated test & UMI test \\
\midrule
Source & DROID & DROID & FastUMI \\
Embodiment & Franka arm & Franka arm & hand-held gripper \\
Camera & two exterior, one wrist & one exterior & on the gripper \\
Pose in the log & robot joint sensors & robot joint sensors & visual odometry \\
\midrule
Episodes & $72{,}348$ & $1{,}000$ & $1{,}000$ \\
Distinct tasks & $48{,}240$ & 960 & 12 \\
Median length & 12.9\,s & 13.4\,s & 16.9\,s \\
Hours & 318.1 & 4.6 & 4.7 \\
Motion facts & $519{,}263$ & $7{,}375$ & $9{,}855$ \\
Facts per episode & 7.2 & 7.4 & 9.9 \\
Grasps per episode & 1.34 & 1.39 & 1.62 \\
\midrule
Training questions & $222{,}734$ & -- & -- \\
Caption-track questions & -- & $30{,}309$ & $38{,}378$ \\
Video-track questions & -- & $34{,}290$ & $40{,}393$ \\
\bottomrule
\end{tabular}
\caption{The training set and the two splits of ActionCap-Bench. Distinct tasks count distinct task instructions.}
\label{tab:data-overview}
\end{table*}

\paragraph{Episodes.}
The training set holds $72{,}348$ DROID episodes, about 318 hours of teleoperation over $48{,}240$ distinct instructions. The teleoperated test set is the $1{,}000$ episodes that follow them in the order of the DROID dataset. Its episodes match training in length, number of facts, and number of grasps. In $6.4\%$ of training episodes, the gripper never closes. We keep them, since their moves are still facts, while every test episode has at least one grasp. The UMI split is different. Its $1{,}000$ episodes come from twelve household tasks of FastUMI, 83 or 84 per task, recorded with a hand-held gripper whose camera moves with it. They are longer, with a median of 16.9\,s against 13.4\,s, they have more facts, 9.9 per episode against 7.4, and $48.8\%$ of them grasp more than once, against $21.7\%$ on the teleoperated split.

\paragraph{Motion facts.}
About a third of the facts are empty moves and another third are carries, and grasps make up $16\%$ to $19\%$ in every set. The distance of a move spreads over all four distance bins of the composer, with a median of 18.4\,cm in training. About half of all moves turn the gripper by $25^\circ$ or more, and one in ten by $60^\circ$ or more. UMI moves are longer, with a median of 30.8\,cm, and turn more often. UMI also has more holds, $6.5\%$ of its facts against under $1\%$ on DROID.

\paragraph{Captions.}
The binned training captions have a median of 140 words. Qwen3-VL-8B off-the-shelf writes 65 words on the teleoperated split and 79 on the UMI split. After training, it writes 138 and 132, close to the length of its targets.

\paragraph{Annotator labels.}
An action log says when a gripper closes without specific object parts. The annotator fills this in, naming an object and a part for nearly every fact and a grip for nearly every grasp. It annotates a destination for $69\%$ of releases and for only $26\%$ of carries. Over the grasps of the training episodes, it uses $7{,}016$ distinct object names and $2{,}305$ distinct part names. Markers, towels, spoons, and lids are the objects grasped most often, and the body, the handle, the top edge, the top, and the rim account for nearly half of the parts held. 

\paragraph{Benchmark answers.}
Log-verified questions are answered by the action log, so their answers follow the motion rather than being balanced by design. Four types are dominated by one answer. On drag or lift, the object is lifted in $93\%$ of teleoperated and $98\%$ of UMI carries. On the teleoperated split, $78\%$ of episodes grasp exactly once, which settles both the grasp count and grips again. On the UMI, the longest move comes after the first grasp in $86\%$ of episodes. These types are $11\%$ of the caption-track questions on the teleoperated split and $7\%$ on the UMI split. On every other type, the most common answer covers $23\%$ to $63\%$ of the questions, and under half on most, so a model cannot achieve a high score by always choosing a common motion.

\begin{table*}[t]
\centering
\small
\setlength{\tabcolsep}{2pt}
\begin{tabular}[t]{lrr}
\toprule
UMI task & Ep. & Len. \\
\midrule
Prepare tableware & 84 & 14.5 \\
Store shoes in shoe cabinet & 84 & 20.1 \\
Get plate and spoon from dish rack & 84 & 13.8 \\
Heat food in microwave & 84 & 20.6 \\
Heat food in toaster oven & 83 & 16.2 \\
Iron clothes & 83 & 16.6 \\
Make sandwich & 83 & 14.1 \\
Open toilet lid & 83 & 13.4 \\
Pour water into cup & 83 & 18.1 \\
Put shoes into storage box & 83 & 18.6 \\
Take items out of drawer & 83 & 17.8 \\
Wash clothes & 83 & 17.4 \\
\bottomrule
\end{tabular}
\hfill
\begin{tabular}[t]{lrrr}
\toprule
RoboFine-Bench source & Clips & Qs & Len. \\
\midrule
BC-Z & 44 & 93 & 17.2 \\
BridgeDataV2 & 47 & 108 & 7.4 \\
DROID-RoboInter & 50 & 128 & 23.3 \\
Galaxea & 50 & 152 & 84.3 \\
RDT & 49 & 98 & 15.3 \\
RH20T-RoboInter & 49 & 122 & 42.7 \\
RoboCoin & 50 & 98 & 18.1 \\
RoboMIND V1 & 32 & 58 & 15.2 \\
RoboMIND V2 & 42 & 76 & 13.1 \\
RT-1 & 50 & 81 & 12.7 \\
\midrule
Total & 463 & $1{,}014$ & 17.8 \\
\bottomrule
\end{tabular}
\hfill
\begin{tabular}[t]{lr}
\toprule
RoboFine-Bench capability & Qs \\
\midrule
Action sequence & 216 \\
Trajectory and orientation & 207 \\
Final configuration & 178 \\
Contact and approach & 153 \\
Target object & 83 \\
Initial configuration & 77 \\
Active actor & 51 \\
Object interaction & 25 \\
Failure and recovery & 14 \\
Body motion & 10 \\
\bottomrule
\end{tabular}
\caption{The twelve tasks of the UMI split, and the sources and question capabilities of the RoboFine-Bench clips we evaluate on. Len. is the median length in seconds and Qs the number of questions.}
\label{tab:data-sources}
\end{table*}

\paragraph{UMI tasks and RoboFine-Bench.}
The UMI split is balanced over its twelve tasks, whose median lengths range from 13.4\,s to 20.6\,s. RoboFine-Bench has no action log. Its 463 clips come from ten robot datasets with 32 to 50 clips each, and range from a median of 7.4\,s on BridgeDataV2 to 84.3\,s on Galaxea. Four capabilities, the action sequence, the trajectory and orientation, the final configuration and the contact and approach, account for three quarters of its $1{,}014$ questions.

\section{Additional Implementation Details}
\label{sec:appx-impl}

\paragraph{LLM annotator.}
The annotator for the training set is Qwen3.8-Flash-Next~\citep{qwen3.8flashnext}. It labels up to 12 facts per episode, with points of contact kept first, and the remaining facts are written without labels. For each fact, it sees one frame at the moment the fact begins. Grasps and releases are shown from the wrist camera and every other fact is shown from the first exterior camera. It also sees the task instruction and the measured facts with their base-frame directions removed. A response is kept only if it parses and has exactly one label per fact. Any label entry that is empty, says it is unclear or states a distance, an angle or a time is set to empty. The annotator labeled $73{,}405$ of the $74{,}591$ DROID episodes. Its prompt is shown in Figure~\ref{fig:prompt-annotator}.

\paragraph{Human audit.}
The annotator for the test splits is Gemini~3.8~Flash~\citep{gemini_38_flash}. Most labeled objects are used only in the question, and their answer is deterministic rather than generated because it comes from action logs. In the test split, there are questions about the objects and parts annotated by LLM and the choices for the questions are other grounded objects in the same scene. Even if the answer is correct by construction, inaccurate object names in the question may cause confusion. As a result, we conduct a human audit with 3 human judges. We randomly sample 300 question-answer pairs with around 60\% about action logs and ask human judges to find the object and event indicated in the questions. While 2 of the 3 judges find the $180\times320$ resolution too low to describe details by eye, all 3 can find the event and objects referred to in the questions 100\% of the time. When asked about objects and parts, 3 human judges achieve 94\%, 94\%, and 95\% accuracy. The failures come from small objects that are hard to find at this resolution and from objects that look alike. However, we found that human judges often describe objects and attributes in different wording when annotating from scratch. For example, a marker is called a pen, and brown is called a dark color or black. Even though the discrepancy exists between the human and LLM annotator regarding the attributes and namings, all human judges agree 100\% that they can understand the question with labels from the annotator.

\paragraph{Judge.}
The ActionCap-Bench caption track is answered by Qwen3-VL-8B~\cite{bai2025qwen3} reading the caption as text with temperature 0. A question it answers with ``the caption does not say'' is not counted as correct, and the same holds for ``cannot tell from the video'' on the video track. Questions that ask for a time interval rather than an option are left out of both tracks.

\paragraph{RoboFine-Bench.}
We evaluate on the 463 clips of RoboFine-Bench whose video is available, with $1{,}014$ multiple-choice questions. Captions are judged by Gemini~3.8~Flash with the prompt, parser and the accuracy metric of RoboFine-Bench at temperature 0.1, and the caption score is the mean of consistency, coverage and anti-hallucination. 

\paragraph{Closed models.}
The closed models in Tables~\ref{tab:main-caption} and~\ref{tab:main-vqa} run zero-shot with their default reasoning setting and an output limit of $8{,}192$ tokens. They caption with the same prompt as our models, and their captions are read by the same judge. On the video track, they answer the questions from the frames, without a caption or an action log, as our models do. 

\section{Prompts}
\label{sec:appx-prompts}

Figure~\ref{fig:prompts} shows the prompts for captioning, video question answering and the judge, and Figure~\ref{fig:prompt-annotator} is the system prompt of the annotator. We keep it fixed across models.

\begin{figure*}[t]
\centering
\small
\fbox{\begin{minipage}{0.96\linewidth}
\textbf{Captioning, system.} You are a robot motion analyst. Describe what the robot's end-effector does in the clip: direction and distance of travel, any rotation, and exactly when the gripper opens or closes. Be specific and quantitative. Report directions in the robot's own frame (forward/backward, left/right, up/down).

\textbf{Captioning, user.} [video] Describe the robot's motion in this clip.

\medskip
\textbf{Video question answering, system.} You answer multiple-choice questions about a robot manipulation video. Watch the video and pick the option it supports. Answer with the option letter only, one per line, numbered to match the questions.

\textbf{Video question answering, user.} [video] Answer these questions about the video.\\
1. \{question\}\\
\hspace*{1em}A. \{option\} \dots\\
Give \{k\} answers, one per line, letter only.

\medskip
\textbf{Judge, system.} You answer multiple-choice questions about a robot manipulation clip.\\
You have NOT seen the clip. All you have is one written description of it. Answer each question using ONLY that description.\\
- Pick the option that the description supports.\\
- If the description does not say, pick the option that says so. That is a real answer, not a failure, and guessing instead makes the result worse.\\
- Do not use general knowledge about how robots usually behave. If the description does not contain it, the description does not say.\\
Answer with the option LETTER only, one per line, in the order the questions are asked, like:\\
1. C\\
2. A

\textbf{Judge, user.} DESCRIPTION OF THE CLIP: \{caption\}\\
QUESTIONS:\\
1. \{question\}\\
\hspace*{1em}A. \{option\} \dots\\
Give \{k\} answers, one per line, letter only.
\end{minipage}}
\caption{Prompts for captioning, video question answering and the caption-track judge. In training, the question-answering system prompt reads ``You answer multiple-choice questions about a robot manipulation clip. Watch the clip and pick the option each question supports. Answer with the option LETTER only, one per line, in the order asked.''}
\label{fig:prompts}
\end{figure*}

\begin{figure*}[t]
\centering
\scriptsize
\fbox{\begin{minipage}{0.97\linewidth}
\ttfamily\raggedright\setlength{\parskip}{3pt}
You label robot manipulation clips.

You are given a task instruction, a numbered list of what the robot's end-effector did (measured from its own sensors, already exact), and one image per numbered point taken at the moment that point begins. Grasps and releases are shown from the wrist camera, close up on what is being touched; everything else is the exterior view of the scene.

You do NOT write a caption and you do NOT estimate distances, angles or times. Those are measured. Your job is WHERE the motion goes, WHAT it acts on, and HOW the gripper meets it.

For each numbered point return:

"object" - the thing this point acts on or moves toward, as a short noun phrase you can see. For a grasp this is WHAT IS PICKED UP, not what it is picked up from: lifting a lid off a pot, the object is "the lid" and the pot is not mentioned here. EVERY MOVEMENT NEEDS ONE. A movement is only described once it says what it is heading for, so "moves 16 cm" is not an answer and neither is null. A movement that runs into a grasp is heading for whatever that grasp closes on, even when the object is still far away or partly out of frame. A movement that backs off after a release is heading away from whatever was released. Use null only when the episode genuinely shows no object at all.

"part" - a region OF that same object, where the gripper goes or touches: "the handle", "the near rim", "the knob", "the top edge". It must be part of "object", never a different thing. This is the most useful field, because it says where to act. The wrist images are close-ups taken at the instant of contact precisely so you can answer this. null only when the object is too small to have parts, or the view really does not show which part.

"grip" - GRASP AND RELEASE POINTS ONLY. How the fingers meet the object, read off the wrist close-up, as a phrase that reads after "the gripper closes". Say where the fingers ARE relative to the object: which side of it they are on, whether they go around it, inside it, under it, or pinch it, and what they have hold of. Describe THIS close-up. Do not reuse a phrase because it fitted a different clip, and do not fall back on one wording for every grasp. "Ending at the surface" is not an answer: a gripper can be at the table and still miss, and what matters is whether the fingers are placed to hold the object. null if the close-up really does not show the fingers.

"relation" - how this point stands to the object, one of: toward, onto, into, over, under, along, away\_from, at. A movement that closes on something is "toward". A grasp is "at". A release is "onto" or "into" depending on where it lands. A retreat is "away\_from".

"destination" - only for a carry or a release: where the object ends up, as a phrase that reads after "put it" -- "on the counter", "in the wooden tray". null otherwise.

"step" - index into "steps", the phase this point belongs to. Phases are the stages of the clip, one per grasp-to-release cycle: a clip that picks one object up and puts it down has one phase, a clip that does that twice has two, and a clip that puts something away and then closes a drawer has two.

Write "steps" FIRST, then label the points against it.

Rules:

- "steps" always has at least one entry. Each is a short phrase for what that phase achieves, in your own words, not a copy of the instruction.

- "steps" is in the order the phases HAPPEN. If the clip picks something up and then puts it down, "pick it up" is entry 0 and "put it down" is entry 1, never the other way round. The caption is assembled in this order, so a reversed list describes the clip backwards.

- Use every entry you write. If you write two phases, some point must belong to each of them.

- Exactly one entry per numbered point, in order, with its index.

- Name what you SEE. Prefer a specific visible object over the instruction's wording, fall back to the instruction only when the view is unclear, and never invent a name.

- No verbs, no measurements, no timing in any field.

- Step indices start at 0 and must not go backwards as the points progress.

- "steps" is never empty. One entry is right for most clips.

Return JSON only, no prose around it. Emit it MINIFIED -- one line, no indentation, no spaces after ':' or ','.

The top-level value is an OBJECT carrying both keys. Never return a bare array.

\{"steps":["lift the plate off the rack","set it down on the counter"],"points":[\{"index":0,"object":"the white plate","part":"the near rim","grip":null,"relation":"toward","destination":null,"step":0\},...]\}

\end{minipage}}
\caption{System prompt of the LLM annotator. The user turn provides the task instruction, one image per fact and the measured facts in order, without base-frame directions.}
\label{fig:prompt-annotator}
\end{figure*}

\section{Caption Composer}
\label{sec:appx-composer}

The composer writes each caption from the motion facts and the labels of the annotator by fixed rules. Table~\ref{tab:vocab} lists the words it uses for magnitudes, and the rest of each sentence comes from a template per type of fact. A reach is written as ``reaches \{distance\} \{axis\} toward \{object\}'', a grasp as ``closes the gripper on \{part\}, \{grip\}'', a carry as ``carries it \{distance\} \{axis\} to \{destination\}'', a release as ``opens the gripper, setting it \{place\}'' and a move away as ``draws back \{distance\} \{axis\} away from \{object\}''. A move that is purely vertical raises or lowers the gripper, and a carry that stays on the surface drags the object across it. Moves shorter than 5\,cm are merged into their neighbors, and no direction is stated for a move under 3\,cm. Each step of the instruction becomes one sentence, ``To \{step\}, the arm \{clause\}, then \{clause\}.'', after the instruction itself. A closing sentence states whether the gripper closes on anything again.

\begin{table}[t]
\centering
\small
\begin{tabular}{p{0.24\linewidth}p{0.66\linewidth}}
\toprule
Quantity & Binned wording \\
\midrule
Distance & about a gripper's width, under 10\,cm; about two gripper widths, 10 to 20\,cm; about a forearm's length, 20 to 35\,cm; most of the arm's reach, over 35\,cm \\
\addlinespace
Axis & straight up, straight down, horizontally, up and across, down and across \\
\addlinespace
Rotation & while holding the same orientation, under $25^\circ$; while turning; while turning sharply, from $60^\circ$ \\
\addlinespace
End of a move & stopping right at, under 1.5\,cm from the next contact; stopping just short of; ending down on the working surface, under 1\,cm; ending just above the working surface, under 4\,cm \\
\bottomrule
\end{tabular}
\caption{The words the composer uses for magnitudes in the binned caption. The metric caption states the distance in centimeters and the rotation in degrees instead.}
\label{tab:vocab}
\end{table}

The two versions of the caption of one training episode are below. They differ only in how magnitudes are expressed.

\begin{quote}
\small
\textbf{Binned.} Pick up the blue ring from the table and put it in the wooden tray. To pick up the blue ring from the table, the arm reaches about two gripper widths horizontally toward the top of the blue ring, while holding the same orientation, then reaches most of the arm's reach down and across toward it, while holding the same orientation, stopping right at it, then closes the gripper on it, around the sides of the ring. To set it down in the wooden tray, the arm carries it about a forearm's length horizontally to the wooden tray, next to the orange ring, while turning, then opens the gripper, releasing the ring into the tray, setting it in the wooden tray, then draws back about a forearm's length up and across away from the interior of the wooden tray, while turning. After that, the gripper does not close on anything again.

\textbf{Metric.} \dots{} the arm reaches 16\,cm horizontally toward the top of the blue ring, while holding the same orientation, then reaches 38\,cm down and across toward it, \dots{} the arm carries it 27\,cm horizontally to the wooden tray, next to the orange ring, while turning $35^\circ$, \dots{} then draws back 31\,cm up and across away from the interior of the wooden tray, while turning $34^\circ$. \dots
\end{quote}

\section{Questions}
\label{sec:appx-questions}

\paragraph{Training questions.}
Training questions only ask facts from an action log, and each has four options with no option for an unstated answer. After capping each question type so that no answer covers more than $\rho = 0.40$ of it, $222{,}734$ questions remain over $72{,}017$ episodes. Table~\ref{tab:train-qa} demonstrates their question types.

\begin{table}[t]
\centering
\small
\setlength{\tabcolsep}{4pt}
\begin{tabular}{llr}
\toprule
Question type & Answer set & Questions \\
\midrule
End height & 4 height bins & 64{,}530 \\
Rotation & no, a little, sharply & 58{,}873 \\
Direction & 5 axes & 36{,}713 \\
Extent & 4 distance bins & 23{,}550 \\
Grasp count & number of grasps & 25{,}918 \\
Next event & 6 event types & 13{,}150 \\
\midrule
Total & & 222{,}734 \\
\bottomrule
\end{tabular}
\caption{Training questions by question type, over $72{,}017$ DROID training episodes.}
\label{tab:train-qa}
\end{table}

\paragraph{Benchmark questions.}
Table~\ref{tab:bench-qa} lists the question types of ActionCap-Bench with their counts. Eleven types are answered from the log. Six ask about the object, the part, the grip, or where a carry ends, and are answered from the labels of the annotator, which on the test set are filtered and audited by humans. Their wrong options are other objects listed in the same scene, including objects the robot never touches. Every question also offers ``the caption does not say'' on the caption track and ``cannot tell from the video'' on the video track, so a model is not forced to guess. Caption-track questions whose answer appears in the task instruction are dropped, since the instruction is part of every caption. This is why the caption track has fewer questions about objects than the video track. Examples of each type are given in Table~\ref{tab:bench-examples}.

\begin{table*}[t]
\centering
\small
\setlength{\tabcolsep}{4pt}
\begin{tabular}{llp{0.42\linewidth}rrrr}
\toprule
 & & & \multicolumn{2}{c}{Teleop.} & \multicolumn{2}{c}{UMI} \\
\cmidrule(lr){4-5}\cmidrule(lr){6-7}
Type & Source & What it asks & Cap. & VQA & Cap. & VQA \\
\midrule
Interval gripper & log & what the gripper does in a time span & 4{,}364 & 4{,}366 & 5{,}483 & 5{,}483 \\
Interval action & log & what the robot mainly does in a time span & 4{,}364 & 4{,}366 & 5{,}483 & 5{,}483 \\
Rotation & log & whether the gripper turns during an event & 2{,}923 & 2{,}924 & 3{,}759 & 3{,}759 \\
Height at event & log & how high the gripper is when an event ends & 2{,}923 & 2{,}924 & 3{,}759 & 3{,}759 \\
Magnitude & log & how far the gripper travels during an event & 2{,}923 & 2{,}924 & 3{,}759 & 3{,}759 \\
Axis & log & which way the gripper moves during an event & 2{,}919 & 2{,}920 & 3{,}759 & 3{,}759 \\
Drag or lift & log & whether a carried object is dragged or lifted & 1{,}267 & 1{,}274 & 1{,}612 & 1{,}612 \\
Grasp count & log & how many times the gripper closes on something & 985 & 986 & 1{,}000 & 1{,}000 \\
Grips again & log & whether the gripper closes again after it first opens & 985 & 986 & 1{,}000 & 1{,}000 \\
Order & log & whether the longest move comes before or after the first grasp & 901 & 901 & 979 & 979 \\
Compare & log & which stretch of the clip covers the most distance & 901 & 901 & 979 & 979 \\
\midrule
Endpoint & label & where the gripper is when a reach or carry ends & 1{,}524 & 1{,}861 & 1{,}213 & 1{,}305 \\
Event object & label & which object an event acts on & 867 & 2{,}227 & 959 & 1{,}610 \\
Grip & label & how the fingers meet the object & 831 & 1{,}350 & 1{,}119 & 1{,}603 \\
Part & label & which part of the object is held & 640 & 1{,}309 & 1{,}505 & 1{,}561 \\
Grasp object & label & what the gripper closes on & 535 & 1{,}362 & 954 & 1{,}603 \\
Destination & label & where the carried object ends up & 457 & 709 & 1{,}056 & 1{,}139 \\
\midrule
Total & & & 30{,}309 & 34{,}290 & 38{,}378 & 40{,}393 \\
\bottomrule
\end{tabular}
\caption{Question types of ActionCap-Bench and their counts on the questions every model in our tables is scored on. Log questions are answered from the action log, and label questions from the labels of the annotator.}
\label{tab:bench-qa}
\end{table*}

\begin{table*}[t]
\centering
\small
\begin{tabular}{lp{0.40\linewidth}p{0.40\linewidth}}
\toprule
Type & Question & Options, answer in bold \\
\midrule
Magnitude & How far does the gripper travel during the reach toward the orange packet? & \textbf{most of the arm's reach, over 35\,cm}; about a gripper's width, under 10\,cm; about a forearm's length, 20 to 35\,cm; about two gripper widths, 10 to 20\,cm \\
Axis & Which way does the gripper move during the reach toward the orange packet? & \textbf{down and across}; across, level with the surface; up and across; straight up \\
Rotation & Does the gripper turn during the reach toward the orange packet? & no, it holds the same orientation; yes, sharply; \textbf{yes, a little} \\
Height at event & When the reach toward the orange packet ends, how high is the gripper above the working surface? & well clear, over 25\,cm; 10 to 25\,cm above it; just above it, under 10\,cm; \textbf{down on the surface} \\
Drag or lift & During carrying the orange packet, is the object dragged along the working surface or carried clear of it? & it is set down and pushed; it is dragged along the surface; \textbf{it is lifted clear of the surface} \\
Interval gripper & What happens to the gripper between 0s and 5.47s? & \textbf{it stays open the whole time}; it opens; it closes; it stays closed the whole time \\
Interval action & What is the robot mainly doing between 0s and 5.47s? & \textbf{reaching toward something}; closing the gripper on something; carrying something \\
Order & Does the single longest stretch of movement happen before or after the gripper first closes? & after it; they happen at the same time; \textbf{before it} \\
Compare & Which stretch of the clip covers the most distance? & carrying the orange packet, 0s to 5.47s; the reach toward the orange packet, 5.47s to 9.33s; \textbf{the reach toward the orange packet, 0s to 5.47s}; carrying the orange packet, 5.47s to 9.33s \\
Grasp count & How many separate times does the gripper close on something? & 0; \textbf{1}; 4; 5 \\
Grips again & After the gripper first opens, does it close on something again? & \textbf{this does not happen in the clip}; yes, it grips again; the gripper never opens in the first place \\
\midrule
Endpoint & When the reach toward the orange packet ends, where is the gripper? & right at the glass coffee pot; \textbf{right at the orange packet}; inside the microwave; right at the black bowl \\
Event object & Which object is the gripper moving toward during the reach, between 0s and 2.4s? & the metal fixture; the blue scissors; the black table; \textbf{the white brush} \\
Grip & How do the fingers meet the orange packet at the first time the gripper closes? & on the paper label of the orange packet; \textbf{around the orange packet}; on the folded corner of the orange packet; on the top edge of the orange packet \\
Part & Which part of the white brush does the gripper take hold of? & the handle of the silver thermos; the bristle end of the white brush; \textbf{the handle of the white brush}; the shaft of the white brush \\
Grasp object & What does the gripper close on at the first time the gripper closes? & the white lid; \textbf{the white brush}; the black table; the blue scissors \\
Destination & Where does the peach shirt end up? & in the white basket; in the cardboard box; \textbf{on the yellow table}; next to the white basket \\
\bottomrule
\end{tabular}
\caption{One question of each type from the teleoperated split, caption track. Every question also has the option ``the caption does not say'', which is left out here.}
\label{tab:bench-examples}
\end{table*}

\section{Additional Experiments}
\label{sec:appx-experiments}

\paragraph{Interpolation weight for every model.}
Table~\ref{tab:alpha-all} showcases the curve of Table~\ref{tab:alpha} for the other three models. All of them peak at the same weights. Captioning on the teleoperated split peaks at the fully fine-tuned model, $\alpha=1$, while question answering on the UMI split and RoboFine-Bench peaks between $\alpha=0.25$ and $0.75$ and falls at $\alpha=1$. The low end differs by model family. At $\alpha=0.25$, many captions of the two Qwen3-VL models shorten to the task instruction alone and fall below their base models on RoboFine-Bench, while the Qwen3.5 models already improve on every track. At $\alpha=0.75$ every model is ahead of its base model on all six tracks. We fix $\alpha=0.75$ before training the larger models and do not tune it per model, since choosing the best $\alpha$ for each would mean choosing on the test set.

\begin{table}[t]
\centering
\small
\setlength{\tabcolsep}{4pt}
\begin{tabular}{lcccccc}
\toprule
 & \multicolumn{2}{c}{Teleop.} & \multicolumn{2}{c}{UMI} & \multicolumn{2}{c}{RoboFine} \\
\cmidrule(lr){2-3}\cmidrule(lr){4-5}\cmidrule(lr){6-7}
$\alpha$ & Cap. & VQA & Cap. & VQA & Cap.$^*$ & VQA \\
\midrule
\multicolumn{7}{l}{\textit{Qwen3-VL-4B}} \\
0    & 32.5 & 46.7 & 26.3 & 49.0 & 51.6 & 43.5 \\
0.25 & 30.4 & 51.9 & 23.0 & 53.3 & 48.1 & 43.2 \\
0.5  & 44.9 & 53.1 & 32.8 & 54.1 & 63.7 & 44.3 \\
0.75 & 47.3 & 53.0 & 33.1 & 51.0 & 65.1 & 45.6 \\
1    & 48.2 & 52.5 & 33.3 & 46.9 & 62.4 & 44.5 \\
\midrule
\multicolumn{7}{l}{\textit{Qwen3.5-4B}} \\
0    & 26.5 & 47.7 & 22.4 & 47.9 & 47.2 & 44.1 \\
0.25 & 35.8 & 53.8 & 30.4 & 55.6 & 56.7 & 47.0 \\
0.5  & 45.1 & 56.1 & 33.1 & 55.9 & 67.7 & 46.9 \\
0.75 & 47.8 & 56.1 & 32.3 & 52.5 & 66.6 & 45.8 \\
1    & 48.6 & 54.3 & 32.7 & 48.5 & 64.7 & 44.3 \\
\midrule
\multicolumn{7}{l}{\textit{Qwen3.5-9B}} \\
0    & 29.8 & 51.0 & 23.1 & 46.7 & 54.5 & 43.0 \\
0.25 & 37.6 & 56.7 & 26.1 & 55.4 & 56.5 & 47.9 \\
0.5  & 47.1 & 57.4 & 33.3 & 54.4 & 67.4 & 45.1 \\
0.75 & 48.7 & 56.4 & 33.6 & 52.4 & 65.8 & 43.2 \\
1    & 48.9 & 53.7 & 33.2 & 48.1 & 63.0 & 42.8 \\
\bottomrule
\end{tabular}
\caption{The interpolation weight $\alpha$ for Qwen3-VL-4B, Qwen3.5-4B and Qwen3.5-9B. Qwen3-VL-8B is in Table~\ref{tab:alpha}.}
\label{tab:alpha-all}
\end{table}

\paragraph{Frame count.}
RoboFine-Bench samples 8 frames per clip by default. To investigate the impact of frame density, Table~\ref{tab:frames} trains the captioner with 8 and 16 frames. 16 frames are better on four of the six tracks, by 0.4\% to 2.0\%. 8 frames are better on the UMI split, by 1.3\% on captioning and 1.1\% on question answering. The differences stay within 2\% in either direction, so the task does not rely on a dense sampling of the clip.

\begin{table}[t]
\centering
\small
\setlength{\tabcolsep}{4.5pt}
\begin{tabular}{lcccccc}
\toprule
 & \multicolumn{2}{c}{Teleop.} & \multicolumn{2}{c}{UMI} & \multicolumn{2}{c}{RoboFine} \\
\cmidrule(lr){2-3}\cmidrule(lr){4-5}\cmidrule(lr){6-7}
Frames & Cap. & VQA & Cap. & VQA & Cap.$^*$ & VQA \\
\midrule
8   & 46.8 & 43.2 & \textbf{35.2} & \textbf{45.1} & 61.9 & 40.1 \\
16  & \textbf{47.2} & \textbf{44.9} & 33.9 & 44.0 & \textbf{63.6} & \textbf{42.1} \\
\bottomrule
\end{tabular}
\caption{Frames per clip, Qwen3-VL-4B trained on captions alone with an earlier
caption set, everything else equal. RoboFine Cap.$^*$ uses the local Qwen3-VL-8B judge, as in Table~\ref{tab:alpha}.}
\label{tab:frames}
\end{table}

\paragraph{What a caption can carry.}
Table~\ref{tab:log-ceiling-appx} splits the caption track of Table~\ref{tab:log-ceiling} by the kind of question, for Qwen3-VL-4B. Log facts are questions whose answer is read from the action log, and vision facts are those about the object, the part or the grip, whose answer comes from the annotator. Training improves both by 13.7 points on log facts and 20.0 points on vision facts. The training captions lead most on vision facts, 86.4\%, where the labels of the annotator add what the log cannot see. On the captions of the fine-tuned model, the judge also answers that the caption does not say less often, 12.3\% of the time against 33.5\% for the base model.

\begin{table}[t]
\centering
\small
\setlength{\tabcolsep}{4pt}
\begin{tabular}{lcccc}
\toprule
Text read by the judge & All & Log & Vision & Not said \\
\midrule
Qwen3-VL-4B & 32.5 & 30.6 & 42.9 & 33.5 \\
\quad + ActionCap & 47.3 & 44.3 & 62.9 & 12.3 \\
\midrule
Rendered action logs & 42.6 & 40.0 & 56.7 & 25.6 \\
Training captions & \textbf{58.3} & \textbf{52.9} & \textbf{86.4} & 8.3 \\
\bottomrule
\end{tabular}
\caption{The teleoperated caption track by kind of question, Qwen3-VL-4B at $\alpha=0.75$. Not said is the share of questions the judge answers with the option that the text does not say.}
\label{tab:log-ceiling-appx}
\end{table}

\paragraph{RoboFine-Bench by source.}
Table~\ref{tab:robofine-source-full} gives the scores behind Table~\ref{tab:robofine-source} for every source of RoboFine-Bench and every model. ActionCap raises the caption score on 39 of the 40 pairs of source and model. The exception is Qwen3.5-4B on Galaxea, by 1.6\%, and Galaxea, whose clips are the longest at a median of 84.3\,s, gains the least on average. On questions, single sources move by up to 19\% in either direction, since each has only 58 to 152 questions. We therefore read the pooled rows, where the fine-tuned models change by $-$0.5\% to +1.9\% on the nine unseen datasets.

\begin{table*}[t]
\centering
\small
\setlength{\tabcolsep}{5pt}
\begin{tabular}{lcccccccc}
\toprule
 & \multicolumn{2}{c}{Qwen3-VL-4B} & \multicolumn{2}{c}{Qwen3.5-4B} & \multicolumn{2}{c}{Qwen3-VL-8B} & \multicolumn{2}{c}{Qwen3.5-9B} \\
\cmidrule(lr){2-3}\cmidrule(lr){4-5}\cmidrule(lr){6-7}\cmidrule(lr){8-9}
Source & Base & +AC & Base & +AC & Base & +AC & Base & +AC \\
\midrule
\multicolumn{9}{l}{\textit{Caption score}} \\
DROID-RoboInter & 59.1 & 73.0 & 52.2 & 73.7 & 60.9 & 75.1 & 58.2 & 74.5 \\
\midrule
BC-Z & 50.4 & 60.5 & 51.7 & 60.9 & 51.3 & 59.3 & 51.0 & 61.8 \\
BridgeDataV2 & 65.6 & 78.7 & 54.6 & 78.4 & 67.2 & 78.4 & 62.9 & 78.5 \\
Galaxea & 51.3 & 55.0 & 55.9 & 54.3 & 48.1 & 50.9 & 55.3 & 56.5 \\
RDT & 48.0 & 60.0 & 51.3 & 62.2 & 52.4 & 63.7 & 54.9 & 64.0 \\
RH20T-RoboInter & 49.7 & 59.1 & 50.1 & 59.9 & 50.7 & 58.9 & 51.1 & 58.3 \\
RoboCoin & 62.7 & 67.3 & 57.9 & 69.2 & 63.9 & 65.8 & 61.0 & 68.5 \\
RoboMIND V1 & 61.2 & 68.8 & 58.3 & 72.3 & 62.6 & 71.6 & 65.4 & 71.9 \\
RoboMIND V2 & 59.4 & 70.6 & 60.8 & 71.2 & 60.8 & 67.7 & 61.5 & 70.1 \\
RT-1 & 66.5 & 73.6 & 57.9 & 74.8 & 69.4 & 74.1 & 70.3 & 71.9 \\
\midrule
Other nine & 57.2 & 66.0 & 55.2 & 66.9 & 58.3 & 65.4 & 59.1 & 66.2 \\
All & 57.4 & 66.8 & 54.9 & 67.6 & 58.6 & 66.5 & 59.0 & 67.2 \\
\midrule
\multicolumn{9}{l}{\textit{VQA accuracy}} \\
DROID-RoboInter & 47.7 & 50.8 & 41.4 & 50.8 & 42.2 & 54.7 & 44.5 & 49.2 \\
\midrule
BC-Z & 37.6 & 50.5 & 37.6 & 47.3 & 42.7 & 45.8 & 37.6 & 48.4 \\
BridgeDataV2 & 43.5 & 45.4 & 45.4 & 45.4 & 42.5 & 54.0 & 39.8 & 43.5 \\
Galaxea & 34.9 & 40.8 & 34.2 & 39.5 & 41.6 & 48.7 & 39.5 & 38.2 \\
RDT & 36.7 & 45.9 & 49.0 & 41.8 & 41.6 & 39.6 & 40.8 & 39.8 \\
RH20T-RoboInter & 44.3 & 41.8 & 40.2 & 36.9 & 39.8 & 41.5 & 36.1 & 35.2 \\
RoboCoin & 53.1 & 48.0 & 50.0 & 54.1 & 51.0 & 51.0 & 53.1 & 52.0 \\
RoboMIND V1 & 56.9 & 37.9 & 56.9 & 50.0 & 60.3 & 44.8 & 46.6 & 48.3 \\
RoboMIND V2 & 52.6 & 55.3 & 55.3 & 56.6 & 59.0 & 53.8 & 56.6 & 46.1 \\
RT-1 & 37.0 & 39.5 & 45.7 & 43.2 & 34.6 & 33.3 & 43.2 & 35.8 \\
\midrule
Other nine & 42.9 & 44.8 & 44.5 & 45.0 & 44.7 & 46.1 & 42.8 & 42.3 \\
All & 43.5 & 45.6 & 44.1 & 45.8 & 44.4 & 47.2 & 43.0 & 43.2 \\
\bottomrule
\end{tabular}
\caption{RoboFine-Bench by source dataset for each base model and its ActionCap model at $\alpha=0.75$. DROID-RoboInter comes from the dataset we train on, and the other nine are unseen. Each model is averaged over the clips and questions it scored, as in Table~\ref{tab:robofine}, so the All rows match it. Clip and question counts per source are in Table~\ref{tab:data-sources}.}
\label{tab:robofine-source-full}
\end{table*}

\paragraph{Caption track by question type.}
Table~\ref{tab:qtypes-full} expands Table~\ref{tab:qtypes} to all 17 question types and all four models. After training, the four models are within 2.2\% of each other on every type answered from the log, and within 6.2\% on the types answered from the labels, where the larger models lead on the grip, the part and the grasped object. The largest gains are on the direction and the distance of each move and on the grip and the part, by 31\% to 51\%. Drag or lift is the only type that falls with training, by 2.5\% to 6.2\%, and the training captions themselves score 80.4\% on it, below every base model. The rendered action logs beat the training captions on three types, the timing of gripper events, drag or lift, and the order of events.

\begin{table*}[t]
\centering
\small
\setlength{\tabcolsep}{4.5pt}
\begin{tabular}{lcccccccccc}
\toprule
 & \multicolumn{2}{c}{Qwen3-VL-4B} & \multicolumn{2}{c}{Qwen3.5-4B} & \multicolumn{2}{c}{Qwen3-VL-8B} & \multicolumn{2}{c}{Qwen3.5-9B} & Rendered & Training \\
\cmidrule(lr){2-3}\cmidrule(lr){4-5}\cmidrule(lr){6-7}\cmidrule(lr){8-9}
Question type & Base & +AC & Base & +AC & Base & +AC & Base & +AC & action logs & captions \\
\midrule
\multicolumn{11}{l}{\textit{Given coarsely or left out}} \\
\quad Interval gripper & 22.8 & 24.6 & 16.4 & 23.7 & 19.8 & 24.6 & 20.5 & 24.8 & 28.6 & 25.8 \\
\quad Interval action & 33.9 & 40.5 & 24.0 & 41.0 & 28.2 & 41.7 & 28.5 & 41.9 & 41.9 & 43.6 \\
\quad Height at event & 18.1 & 23.7 & 9.6 & 25.1 & 18.5 & 24.2 & 13.3 & 25.3 & 20.5 & 26.1 \\
\quad Compare & 18.2 & 27.0 & 12.7 & 25.9 & 17.1 & 27.2 & 14.1 & 27.1 & 30.1 & 31.5 \\
\midrule
\multicolumn{11}{l}{\textit{Stated in the caption}} \\
\quad Axis & 27.6 & 64.6 & 14.7 & 65.4 & 26.5 & 66.4 & 17.7 & 65.2 & 33.1 & 79.0 \\
\quad Magnitude & 5.9 & 38.7 & 2.1 & 38.5 & 8.6 & 39.8 & 4.9 & 40.0 & 25.7 & 61.5 \\
\quad Rotation & 32.9 & 47.6 & 34.6 & 48.2 & 32.1 & 46.3 & 35.4 & 48.5 & 44.1 & 68.4 \\
\quad Drag or lift & 90.8 & 85.3 & 86.6 & 84.1 & 90.6 & 84.4 & 88.7 & 84.5 & 91.7 & 80.4 \\
\addlinespace
\quad Grasp count & 65.9 & 84.7 & 72.9 & 85.2 & 67.4 & 85.9 & 76.3 & 86.6 & 94.6 & 96.0 \\
\quad Order & 39.1 & 49.9 & 35.0 & 49.4 & 41.4 & 50.6 & 39.3 & 49.7 & 59.2 & 51.2 \\
\quad Grips again & 52.9 & 74.5 & 50.5 & 74.2 & 57.2 & 75.8 & 57.1 & 75.4 & 60.1 & 87.6 \\
\addlinespace
\quad Endpoint & 57.2 & 72.0 & 49.9 & 74.2 & 57.3 & 73.0 & 51.8 & 73.7 & 72.0 & 85.4 \\
\quad Event object & 66.4 & 73.5 & 71.6 & 76.1 & 66.8 & 76.4 & 72.5 & 79.5 & 83.2 & 84.1 \\
\quad Grip & 23.2 & 54.4 & 15.7 & 55.4 & 21.3 & 57.9 & 18.8 & 60.0 & 27.6 & 93.3 \\
\quad Part & 17.8 & 49.3 & 10.8 & 51.8 & 16.8 & 53.5 & 13.9 & 55.5 & 18.3 & 90.6 \\
\quad Grasp object & 37.6 & 60.6 & 21.3 & 60.7 & 35.3 & 62.2 & 26.0 & 65.8 & 60.4 & 82.2 \\
\quad Destination & 27.6 & 49.9 & 12.9 & 55.8 & 30.6 & 54.0 & 20.6 & 54.3 & 57.5 & 80.7 \\
\midrule
All & 32.5 & 47.3 & 26.5 & 47.8 & 31.6 & 48.2 & 29.8 & 48.7 & 42.6 & 58.3 \\
\bottomrule
\end{tabular}
\caption{Caption track accuracy on the teleoperated split by question type, for each base model and its ActionCap model at $\alpha=0.75$, and for the text derived from the action logs in Table~\ref{tab:log-ceiling}. The types and their counts are listed in Table~\ref{tab:bench-qa}.}
\label{tab:qtypes-full}
\end{table*}

\section{Qualitative Examples}
\label{sec:appx-qualitative}

\begin{figure*}[p]
\centering
\includegraphics[width=\textwidth,height=0.91\textheight,keepaspectratio]{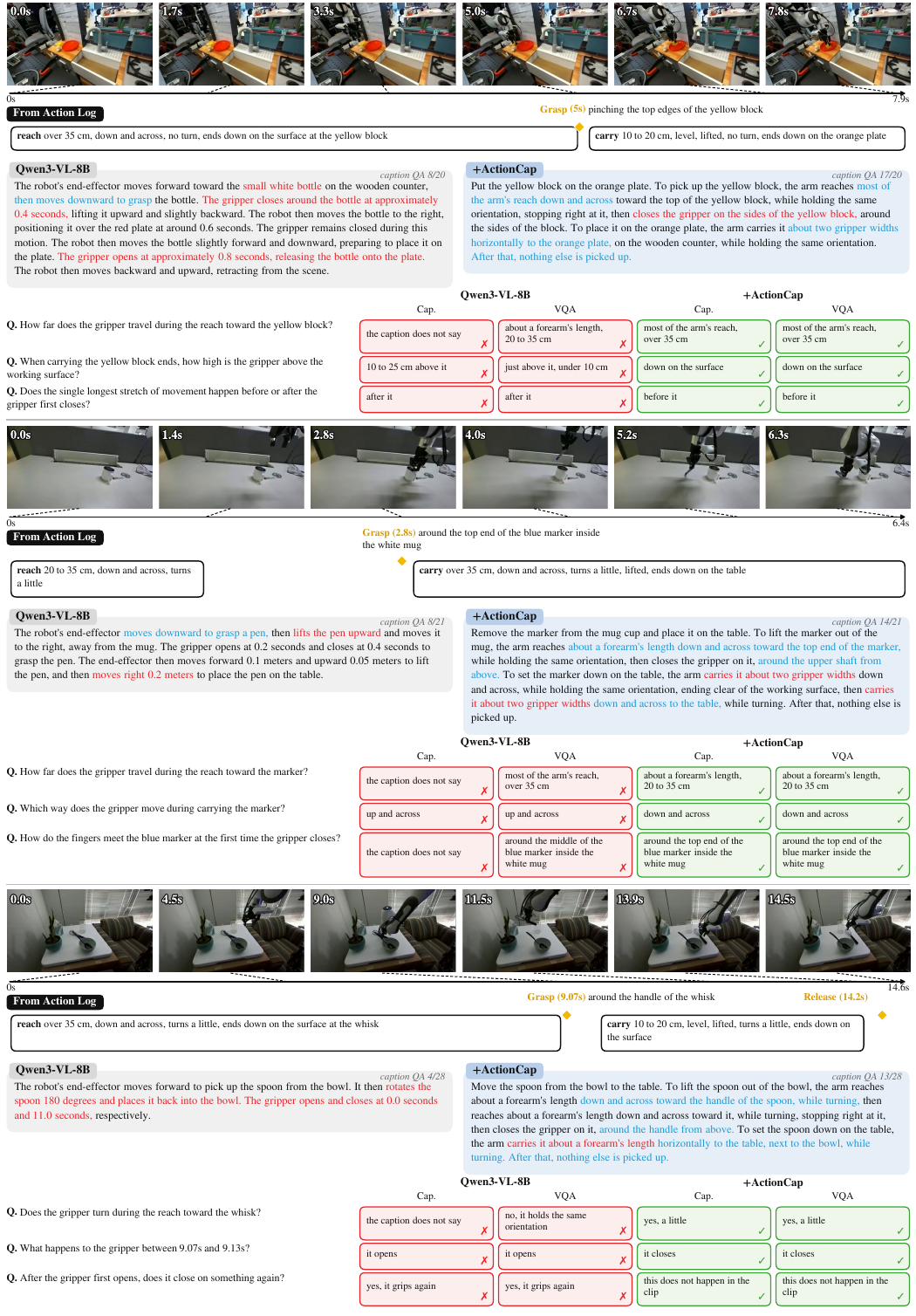}
\caption{Examples from the teleoperated split, Qwen3-VL-8B before and after training with ActionCap. The boxes under the timeline give the motion recorded in the log. Blue marks caption text that matches the log and red marks text that contradicts it. Cap. is the answer of the judge from the caption and VQA is the answer of the model from the video.}
\label{fig:qual-droid}
\end{figure*}

\begin{figure*}[p]
\centering
\includegraphics[width=\textwidth,height=0.93\textheight,keepaspectratio]{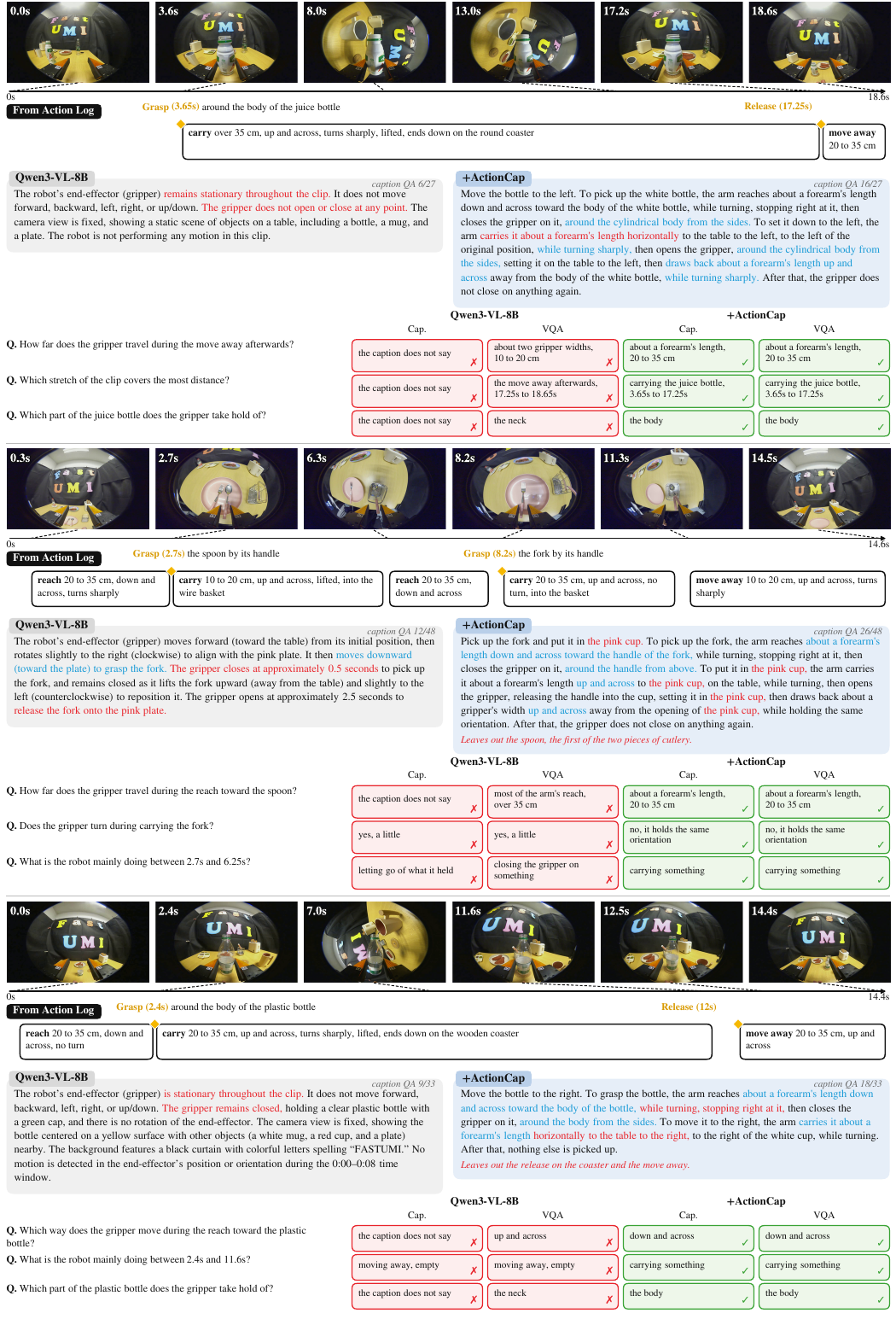}
\caption{Examples from the UMI split, in the same format as Figure~\ref{fig:qual-droid}. None of the models saw this hand-held gripper in training.}
\label{fig:qual-umi}
\end{figure*}

\begin{figure*}[p]
\centering
\includegraphics[width=\textwidth,height=0.93\textheight,keepaspectratio]{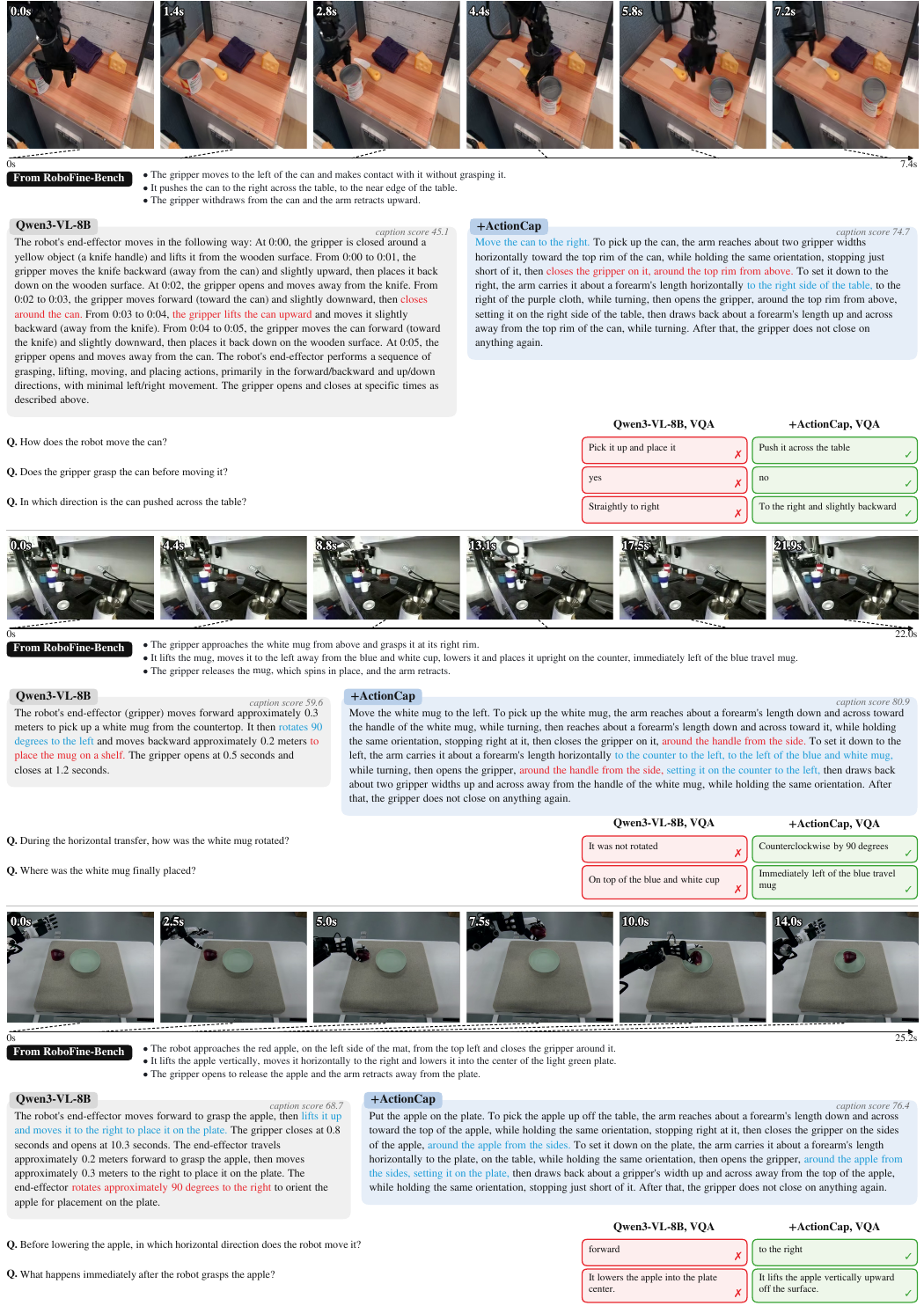}
\caption{Examples from RoboFine-Bench. The ground truth is the facts annotated by RoboFine-Bench, the caption score is from its Gemini~3.8~Flash judge and the questions are answered from the video.}
\label{fig:qual-robofine}
\end{figure*}

Figures~\ref{fig:qual-droid}, \ref{fig:qual-umi} and~\ref{fig:qual-robofine} show three more examples from each benchmark. They show where ActionCap helps. On each benchmark, we present clips of different tasks. For each clip, we show questions that ActionCap answers correctly. On the teleoperated split, the base model names the wrong object in the block example, makes up a release that never happens, and turns the whisk around and back into the bowl. Qwen3-VL-8B + ActionCap describes the reach distances, the turns, and the grasp correctly, but it understates the carry of the marker and closes on the sides of the block rather than its top edges. On the UMI split, the base model reports a gripper that never moves in two of the three clips, because the camera moves with it. Qwen3-VL-8B + ActionCap describes the reach, the grasp and the carry in each clip, but it calls the carries level when they rise, puts the cutlery in a pink cup instead of a wire basket and leaves out the spoon. On RoboFine-Bench, the base model has the robot pick up the can that is only pushed and places the mug on a shelf. Qwen3-VL-8B + ActionCap describes the final placement correctly in all three clips, but it also says the gripper closes on the can, and it holds the mug by its handle rather than its rim.

